%% file: neurips_alternate_cam_ready.tex
\documentclass{article}

    \PassOptionsToPackage{numbers, compress}{natbib}

 \usepackage[main, final]{neurips_2026}

\usepackage[utf8]{inputenc} %
\usepackage[T1]{fontenc}    %
\usepackage{hyperref}       %
\usepackage{url}            %
\usepackage{booktabs}       %
\usepackage{colortbl}       %
\usepackage{amsfonts}       %
\usepackage{nicefrac}       %
\usepackage{microtype}      %
\usepackage{xcolor}         %
\usepackage{xspace}
\usepackage{wrapfig}
\usepackage{graphicx}
\usepackage{subcaption}
\usepackage{multirow}
\usepackage{tabularx}
\usepackage{titletoc}
\usepackage{amssymb}
\usepackage{courier}

\usepackage[acronym]{glossaries}
\glsdisablehyper
\newacronym{cmit}{CMIT}{Cross-Modal Information Transfer}
\newacronym{nocs}{NOCS}{Normalized Object Coordinate Space}
\newacronym{udf}{UDF}{Unsigned Distance Field}
\newacronym{fm}{FM}{Foundation Model}
\newacronym{llm}{LLM}{Large Language Model}
\newacronym[shortplural={3DGS},longplural={3D Gaussian Splats}]{3dgs}{3DGS}{3D Gaussian Splat}
\newacronym{nerf}{NeRF}{Neural Radiance Field}
\newacronym{lora}{LoRA}{Low-Rank Adaptation}
\newacronym{slat}{SLAT}{Structured LATent}
\newacronym{vlm}{VLM}{Vision-Language Model}
\newacronym{nvs}{NVS}{Novel View Synthesis}
\newacronym{wsd}{WSD}{Warmup-Stable-Decay}
\newacronym{lns}{LNS}{LayerNorm Scaling}
\newacronym{fps}{FPS}{Farthest Point Sampling}
\newacronym{ndc}{NDC}{Normalized Device Coordinate}

\usepackage{cleveref}
\crefname{section}{Sec.}{Secs.}
\Crefname{section}{Section}{Sections}
\crefname{table}{Tab.}{Tabs.}
\Crefname{table}{Table}{Tables}
\crefname{figure}{Fig.}{Figs.}
\Crefname{figure}{Figure}{Figures}
\crefname{appendix}{Appendix}{Appendices}
\Crefname{appendix}{Appendix}{Appendices}

\newcommand{\modelname}{\texttt{OmniDiMM}\xspace}
\newcommand{\best}[1]{\textbf{#1}}
\newcommand{\second}[1]{\underline{#1}}

\newcommand{\ie}{\emph{i.e.}\xspace}
\newcommand{\eg}{\emph{e.g.}\xspace}
\newcommand{\etal}{\emph{et al.}\xspace}
\newcommand{\degree}{^\circ}
\newcommand{\affil}[1]{\textsuperscript{#1}}
\newcommand{\omnilogo}{%
    \raisebox{-0.05em}{\includegraphics[height=1.1em]{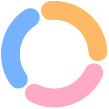}}%
}

\definecolor{opink}{HTML}{F2ADC3}
\definecolor{oorange}{HTML}{F3AD5B}
\definecolor{oblue}{HTML}{5A89E1}

\IfFileExists{latexml.sty}{\usepackage{latexml}}{\newif\iflatexml}
\iflatexml
\title{
OmniDiMM: Bridging
\textcolor{oblue}{1D},
\textcolor{opink}{2D}, and
\textcolor{oorange}{3D} with
\\Any-to-Any Multimodal Modeling
}%
\else
\title{
\omnilogo mniDiMM: Bridging
\textcolor{oblue}{1D},
\textcolor{opink}{2D}, and
\textcolor{oorange}{3D} with
\\Any-to-Any Multimodal Modeling
}%
\fi

\author{
\begin{tabular}{c}
Jason Toskov\affil{1,*},
Oriol Barbany\affil{1,2,*},
Rishubh Singh\affil{1,*},
Jinya Sakurai\affil{1},
Efe Tarhan\affil{1} \\
O\u{g}uzhan Fatih Kar\affil{3},
Roman Bachmann\affil{3},
Amir Zadeh\affil{4},
Jesse Allardice\affil{3},
Chuan Li\affil{4}, \\
Carme Torras\affil{2},
Afshin Dehghan\affil{3},
Amir Zamir\affil{1}
\\[0.3em]
\normalfont
\affil{1}Swiss Federal Institute of Technology Lausanne (EPFL)
\normalfont
\enspace
\affil{2}IRI, CSIC--UPC \enspace
\normalfont
\affil{3}Apple \enspace
\affil{4}Lambda AI
 \\
[0.3em]
\normalfont
\textcolor{blue}{\href{https://omnidimm.epfl.ch/}{https://omnidimm.epfl.ch/}}
\iflatexml\\[0.3em]\textsuperscript{*}Equal Contribution \& Corresponding Authors\fi
\end{tabular}
}

\begin{document}

\maketitle

\vspace{-2.5em}
\begin{center}
    \includegraphics[width=0.95\textwidth]{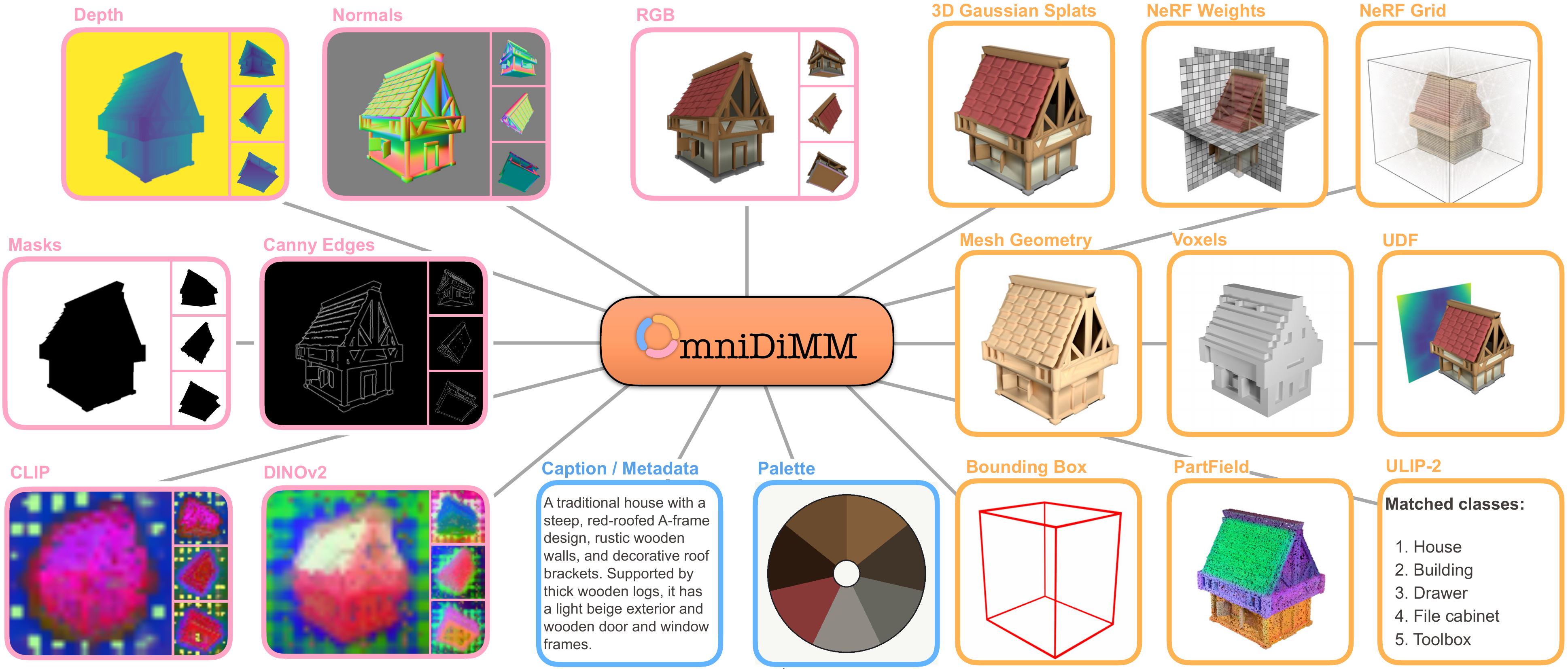}
    \captionsetup{type=figure}
    \captionof{figure}{We introduce \modelname, an any-to-any model that jointly processes a diverse set of 1D, 2D and 3D modalities. \modelname can predict any modality conditioned on any one (or multiple) other modalities, enabling \textbf{out-of-the-box cross-modality prediction across dimensionalities}. The learned multimodal representations show strong performance on downstream tasks requiring both 2D and 3D understanding, including 3D pose prediction and grasp proposal.
    }
    \label{fig:pull}
\end{center}

\iflatexml\else
\begingroup
\renewcommand\thefootnote{}
\begin{NoHyper} %
\footnotetext{* Equal Contribution \& Corresponding Authors}
\end{NoHyper}
\addtocounter{footnote}{-1}
\endgroup
\fi

\begin{abstract}
The physical world is spatially three-dimensional, yet existing large-scale multimodal models are often built mostly around 1D, 2D and 2.5D modalities. To move toward a more complete and actionable understanding of physical reality, methods that natively model and generate across 1D, 2D, and 3D modalities are desirable.
We present \modelname, an any-to-any foundation model trained on diverse 3D including meshes, Gaussian splats, voxels, and \Glsentryshortpl{nerf}; 2D such as images; and 1D modalities like text. We develop tokenizers for diverse 3D modalities, such as triplanes of \Glsentryshort{nerf} weights, \Glsentryshortpl{udf}, and \Glsentryshortpl{3dgs}, that convert them into discrete tokens, which enables multimodal masked modeling for joint training.
Out of the box, \modelname can directly perform standard tasks such as novel-view image synthesis and 3D generation from images, where it matches or outperforms existing specialized methods. As an any-to-any model, it can also convert between different 3D representations, such as \Glsentryshort{nerf} weights and \Glsentryshortpl{udf}, and generate various 3D modalities from 2D inputs, including DINOv2 features and surface normals.
Joint training across 3D modalities also leads to improved transfer performance on downstream tasks such as grasping, classification, and object pose prediction. We scale to 1T tokens across 1M objects and a 1B-parameter model. Pretrained models, training code, and the multimodal dataset are available on the \textcolor{blue}{\href{https://omnidimm.epfl.ch/}{project page}}.
\end{abstract}

\glsresetall
\section{Introduction}
\label{sec:intro}

\begin{wrapfigure}{r}{0.40\linewidth}
    \vspace{-3em}
    \centering
    \includegraphics[width=\linewidth]{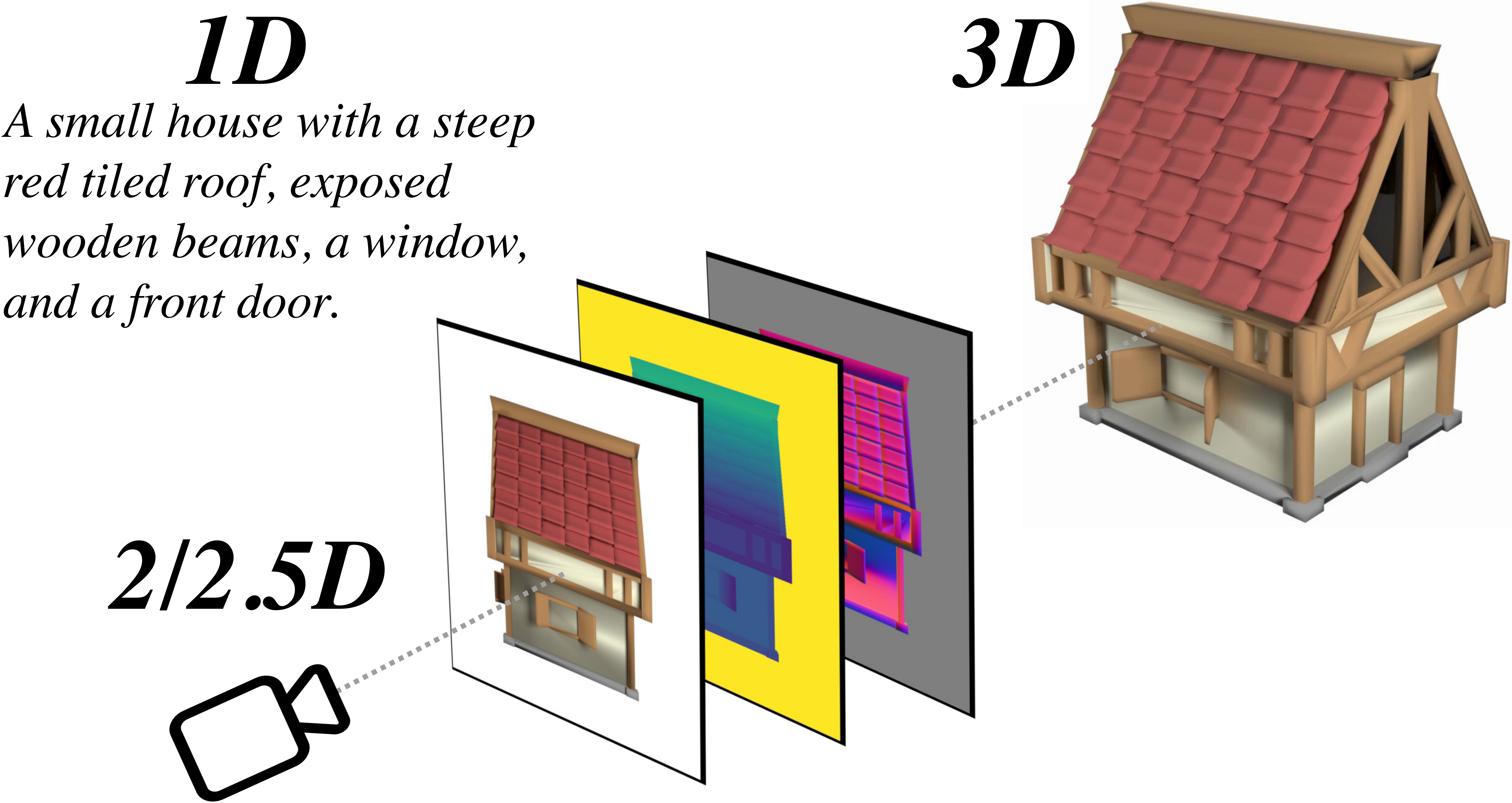}
    \caption{\textbf{Text, images, depth maps, and surface normals are views of a shared 3D physical reality}. Most existing FMs have been trained on data representing these (comparatively lossy) 1D and 2/2.5D projections of reality. \modelname can, in addition, model 3D data that give rise to these projections.}
    \label{fig:inspiration}
    \vspace{-1em}
\end{wrapfigure}

Multimodal learning has made progress in relating 1D and 2D modalities to one another, jointly handling text, images, and tens of 2D and 2.5D modalities such as depth and surface normals in a single network~\cite{4m,4m21,lu2023unifiedio,lu2023uio2}. These modalities are, however, projections of a 3D world (\cref{fig:inspiration}), and relating explicit 3D representations, like meshes~\cite{feng2018meshnetmeshneuralnetwork}, \glspl{nerf}~\cite{mildenhall2020nerf}, \gls{3dgs}~\cite{kerbl20233dgaussiansplatting}, to 1D and 2D modalities has received less attention. Existing work typically finetunes a \gls{vlm}~\cite{deng20253dllavageneralist3dlmms,reason3d} to accept one 3D format~\cite{hong20233d,qi2024shapellm,huang2024embodied,fu2024scenellmextendinglanguagemodel}, generates one 3D output from text or images~\cite{ye2025shapellm,Sahoo2025AligningTI}, or contrastively aligns one 3D modality with text and images~\cite{wang2024omnibindlargescaleomnimultimodal,srivastava2024omnivec2}. In each case, the 3D side of these models is trained largely in isolation.

Why should one model natively span 1D, 2D, and 3D? First, 3D representations are often more actionable (e.g., for planning), while lower dimensions are easier to sense (e.g., with an ordinary camera). Joint modeling of the lower dimensions and 3D bridges the gap. The representation learned this way transfers to tasks that require relating a 2D observation to its 3D geometry, such as grasp proposal, motion planning, and object pose estimation (\cref{sec:transfer}). Second, the 3D source is the common cause of every 2D view, so it is the most direct supervision for relating views to one another: adding 3D modalities to an otherwise identical 2D model improves novel-view synthesis at matched compute (\cref{tab:2donly_ablation}). Third, a model that treats every modality as both input and target performs tasks no specialized model is trained for, such as translating a NeRF into a UDF or texturing a mesh from a palette. Finally, under-constrained tasks like text$\rightarrow$3DGS become tractable by routing through easier modalities, like RGB views before the 3D output (\cref{sec:chaining}).

We present \modelname, an any-to-any \textit{\textbf{omni}-\textbf{dim}ensional \textbf{m}ultimodal \textbf{m}odel} trained jointly across \textbf{20 diverse 1D, 2D and 3D modalities} (\cref{fig:pull}). These include 3D modalities such as meshes, \glspl{nerf} \cite{mildenhall2020nerf}, \gls{3dgs} \cite{kerbl20233dgaussiansplatting}, voxels, \glspl{udf}, 3D part features~\cite{liu2025partfield} and global features~\cite{xue2024ulip2}, which are jointly trained with multi-view 2D modalities such as RGB, depth and CLIP feature maps, as well as text (1D). \modelname unifies the heterogeneous data space of each modality by mapping all inputs into a shared discrete token space (\cref{fig:tokenizers}), enabling cross-modal learning with a joint multimodal masked modeling objective independent of each modality's complexities. 
To accomplish this, we develop \textbf{novel tokenizers for 7 diverse 3D modalities} by transforming these modalities into a dense space which can be tokenized with VQ-VAE~\cite{van2017neural} based techniques (\cref{sec:data_and_tokenization}).\looseness=-1

As with any-to-any models for 1D and 2D data~\cite{4m,4m21}, \modelname can flexibly condition on, and generate, arbitrary combinations of modalities without the performance degradation often associated with multitask learning~\cite{standley2020tasks}, covering $n$ modalities in a single model instead of $\mathcal{O}(n^2)$ task-specific models. This single any-to-any architecture enables strong out-of-the-box performance on standard generative tasks, such as \gls{nvs} and 3D generation (\cref{sec:nvs_3dgen}), and unlocks novel feed-forward capabilities, such as direct translation between different 3D representations (e.g. predicting a \gls{nerf} from a \gls{3dgs} input, or a mesh from voxels). \modelname also enables steerable generation from any set of conditioning modalities, such as \gls{3dgs} from text and voxels (\cref{sec:generation}).
Our core contributions are summarized as follows:

\noindent$\bullet$ \textbf{A Native 1D-2D-3D Multimodal Model.} \modelname resolves arbitrary input-output queries across 20 modalities, matches specialized models on \gls{nvs} and 3D generation, and performs tasks no existing model does, such as NeRF$\rightarrow$UDF translation.

\noindent$\bullet$ \textbf{Novel 3D Tokenization Strategies.} We develop seven novel discrete tokenizers for complex 3D representations, including \glspl{nerf}, Voxels, \glspl{udf}, \glspl{3dgs} and 3D features, enabling joint training.%

\noindent$\bullet$ \textbf{3D-Aware Representations.} \modelname yields representations that give geometrically consistent generations and strong transfer to tasks such as grasp and object pose prediction.

We show that joint training across heterogeneous dimensionalities prevents multitask degradation when operating on 3D modalities, and yields robust cross-modal representations. This unlocks strong downstream transfer performance and provides new insights into multimodal 3D training at scale.

\section{Related Works}
\label{sec:related_works}
Most recent works on \glspl{fm} unifying multiple modalities have primarily focused on images and text \cite{radford2021clip,li23blip2,liu2023llava,Deitke2024MolmoAP}. Beyond this, several works incorporate additional modalities by unifying all input sources through tokenization \cite{van2017neural,devlin-etal-2019-bert,esser2020taming}, which abstracts modality-specific nuances \cite{4m,4m21,lu2023unifiedio,lu2023uio2,reed2022gato,wang2022ofa,xie2024showo,xie2025showo2}. In particular, works such as 4M~\cite{4m}, 4M-21~\cite{4m21} and Unified-IO~\cite{lu2023unifiedio} have made large strides towards unification by jointly training a single model on a diverse set of up to 21 modalities. 
However, these efforts have largely omitted 3D data, which presents unique challenges. These include handling heterogeneous representation formats, the irregular or high-dimensional nature of its underlying structures, and the need to model complex spatial transformations.

Bringing 3D into this multimodal paradigm is an active area of research. A common strategy is to finetune existing \glspl{vlm} to ingest a single 3D format~\cite{hong20233d,qi2024shapellm,huang2024embodied,fu2024scenellmextendinglanguagemodel} or 2.5D signals~\cite{jain2025unifying2d3d,jain2024odinsinglemodel2d} alongside language, often for segmentation or grounding tasks and with the 3D components trained in relative isolation~\cite{deng20253dllavageneralist3dlmms,kareem2024paris3d,zhu2025llava3dsimpleeffectivepathway,reason3d}. Other approaches learn to predict a specific 3D output~\cite{ye2025shapellm,Sahoo2025AligningTI}, align 3D features with pretrained 1D and 2D embeddings via contrastive learning~\cite{xue2023uliplearningunifiedrepresentation,xue2024ulip2,zhang2024tamm,wang2024omnibindlargescaleomnimultimodal,srivastava2024omnivec2}, or perform 3D generation conditioned on other modalities~\cite{zhang2024clay,tang2024cycle3dhighqualityconsistentimageto3d,hunyuan3d2025hunyuan3domni,cheng2023sdfusion}, usually images or text. Although strong 2D \glspl{fm} exhibit some emergent 3D awareness~\cite{elbanani2024probing} and can be adapted to 3D-related tasks~\cite{lu2023uio2,agarwal2025cosmos,zhou25dinowm}, they still cannot natively ingest explicit 3D representations, limiting their ability to fuse 2D observations with explicit 3D geometric information. As a result, existing approaches remain restricted to specific tasks, a small set of modalities, or a single 3D representation. In contrast, \modelname is pretrained jointly on a large-scale dataset spanning text, and diverse 2D and 3D modalities, enabling any-to-any prediction across 1D, 2D, and 3D modalities in a single model, unlocking new capabilities such as cross-3D translation and steerable 3D generation.

A related line of work is \gls{nvs}, which is typically addressed by specialized, camera-conditioned diffusion-based models \cite{liu2023zero1to3,le2024diffusiongenerate,wen2024ouroboros3d}. However, these approaches are often restricted to a single fixed input type. In contrast, \modelname can perform this task out of the box, while flexibly incorporating more conditioning signals such as additional RGB or depth images. This same flexibility also allows distilling powerful 3D representations developed by multi-view reconstruction methods \cite{mildenhall2020nerf,kerbl20233dgaussiansplatting,wang2025vggt,mast3r_eccv24,wang2024dust3rgeometric3dvision} into \modelname in the form of a modality that is included during pretraining.\looseness=-1

\section{Data, Modalities \& Tokenization}
\label{sec:data_and_tokenization}
\vspace{-0.5em}
Training a multimodal any-to-any \gls{fm} is simplified by access to an aligned multimodal dataset,  which enables the learning of inter-modality relationships~\cite{4m}. To our knowledge, no such resource with diverse modalities exists for 3D data. We therefore construct one by augmenting publicly available 3D data. For \modelname, we focus on object-level mesh data from Objaverse-XL \cite{Deitke2023ObjaverseXLAU}, as it is the largest-scale publicly available form of textured 3D data. We use these textured meshes to create aligned modalities through geometric transformations (\glspl{udf}, voxels, etc.), neural representations (\gls{nerf}, etc.), rendering (RGB, depth, etc.), and pseudo-labeling (CLIP, DINOv2, etc.).

We train \modelname on a diverse set of 3D, multi-view 2D and 1D modalities through joint masked modeling of all modalities. This requires compressing data from each modality into discrete \textit{tokens}. However, techniques and models to tokenize most of the 3D modalities do not currently exist. Therefore, we create novel tokenizers for seven 3D modalities like \gls{nerf} weights, \glspl{udf}, and \glspl{3dgs}.

\subsection{3D Modalities}
\label{sec:3d_modalities}

We include nine 3D modalities in \modelname: \textit{Meshes}, \textit{Voxels}, \textit{\glspl{udf}} and \textit{3D bounding boxes} to aid understanding at varying levels of geometric detail; \textit{\glspl{3dgs}} \cite{kerbl20233dgaussiansplatting} and \textit{\gls{nerf}} \cite{mildenhall2020nerf} \textit{weights} to enable high-quality textured 3D generation; \textit{\gls{nerf} grids}~\cite{hu2023nerf} to represent explicit spatially organized texture information and finally \textit{Part features} \cite{liu2025partfield} and \textit{ULIP-2 embeddings} \cite{xue2024ulip2}, to embed an understanding of the local multi-scale relationships of object parts and global semantics, respectively. We choose these modalities to both represent different variations of geometric, semantic, and texture information, and enable compatibility with various common 3D model types. \cref{supp:pseudolabeling_modalities} provides a full description of these modalities.

To process these modalities, we require a tokenizer specific to each 3D modality. While tokenization of 1D~\cite{devlin-etal-2019-bert,touvron2023llama} and 2D modalities~\cite{agarwal2025cosmos,4m21} has been well-explored in prior works, models for the tokenization of 3D modalities are comparatively under-developed and either do not effectively scale to higher resolution data, are not abstracted enough to fit our modeling approach, or simply do not exist for a given modality.
3D modalities often have a more complex structure to account for, e.g., the consideration of empty space and non-uniform level of detail throughout a 3D model, such as the millions of Gaussians in a \gls{3dgs} \cite{kerbl20233dgaussiansplatting} or the sparse structure of \glspl{slat}~\cite{xiang2025structured}. Such data forms are challenging to tokenize with the well-studied techniques used for image-like and video-like data, complicating the process of learning tokenizers for these 3D modalities.

\begin{figure}[t]
  \centering
  \includegraphics[width=0.8\textwidth]{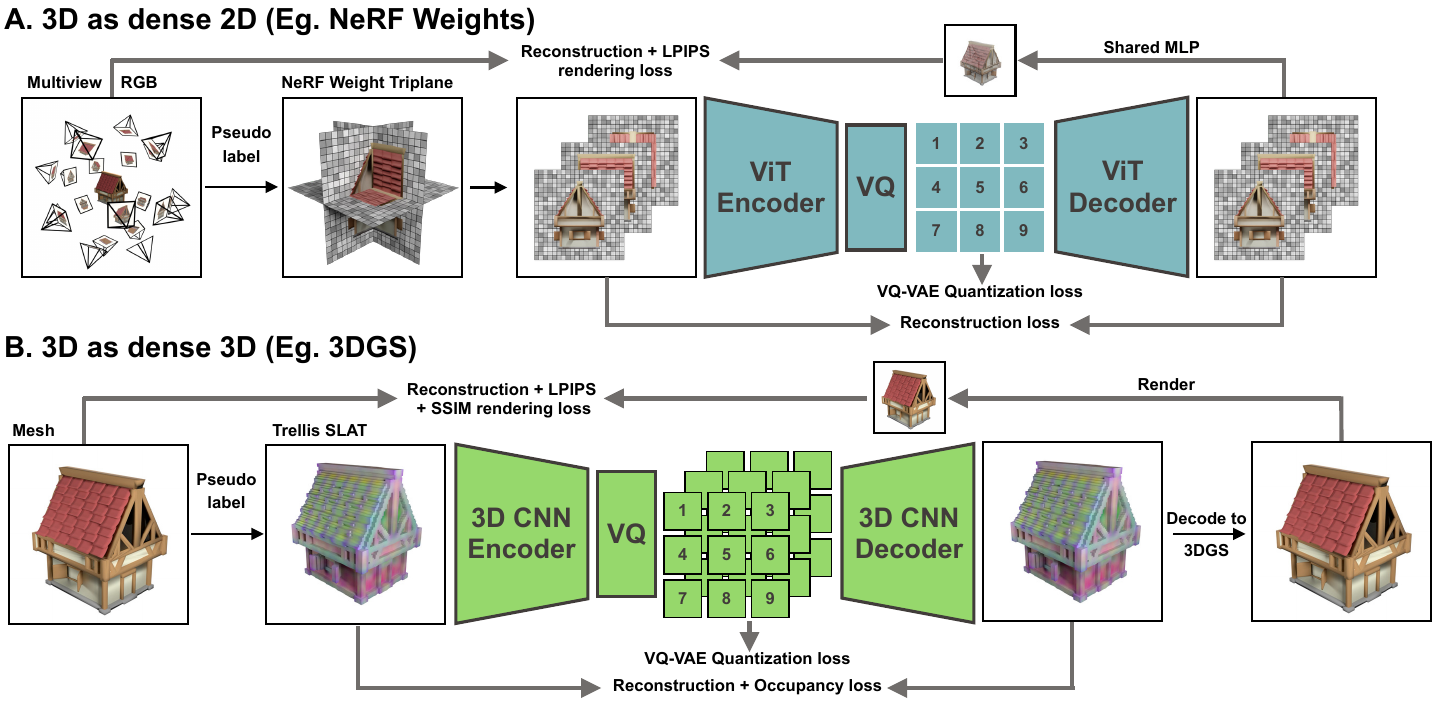}
  \caption{\textbf{3D Modality Tokenization:} We develop new tokenizers for 3D modalities with challenging to tokenize data formats. We cast these modalities into a space that is compatible with well-studied spatial VQ-VAE tokenizer architectures. \textbf{A)} We cast \gls{nerf} weights and part features as \textit{triplanes}, which are split into multi-channel 2D data that are each tokenized with a 2D ViT tokenizer. \textbf{B)} We cast \glspl{udf}, voxels, \glspl{3dgs} and \gls{nerf} grids as dense 3D grids, which are tokenized with a 3D-CNN. Many modalities required tokenizer-specific training changes, such as rendering losses for \glspl{nerf} and \glspl{3dgs} and occupancy losses for \glspl{slat}; details are in \cref{supp:tokenizer_training}.}
  \label{fig:tokenizers}
\vspace{-1.5em}
\end{figure}

Instead of operating directly on these modalities, we curate our modality-generation methods to transform their complex structures into a form compatible with dense spatial VQ-VAE architectures \cite{van2017neural} (\cref{fig:tokenizers}), broadly described below. Additionally, we design modality-specific loss functions to enable high-quality reconstructions while maintaining a high level of abstraction. We include detailed descriptions and analyses of each of our tokenizers in \cref{supp:tokenizer_training}.

\textbf{3D as dense 2D:} \textit{\gls{nerf} weights} and \textit{Part features} are represented as \textit{triplanes}~\cite{hong2024lrm} predicted by generalizable \gls{nerf} (Instant3D) \cite{instant3d2023} and part prediction (PartField) \cite{liu2025partfield} models, respectively. These triplanes consist of 3 dense multi-channel 2D feature tensors which we tokenize using a modality-specific ViT-based \cite{dosovitskiy2020image} VQ-VAE tokenizer \cite{van2017neural}. 

\textbf{3D as dense 3D:} \textit{\glspl{3dgs}} can be decoded from a sparse 3D \gls{slat} which encodes high-fidelity 3D details. We densify \glspl{slat} from Trellis~\cite{xiang2025structured} via zero padding to obtain a dense 3D grid representing \textit{\glspl{3dgs}}. \textit{Voxels}, \textit{\glspl{udf}} and \textit{\gls{nerf} grids} are cast as dense 3D grids representing occupancy, distance to surface and RGB/density respectively and we train a 3D convolutional~\cite{tran2015learning} VQ-VAE \cite{van2017neural} on top of them.\looseness=-1

\textbf{Other 3D modalities:} \textit{ULIP-2 embeddings} are tokenized with a Bottleneck MLP~\cite{bachmann2023scaling} based on a discrete VAE with Memcodes \cite{mama2021nwt}. \textit{3D bounding boxes} are binned, represented as text strings and tokenized using the Llama-2 tokenizer~\cite{touvron2023llama}. Finally, for \textit{Meshes} we use the pretrained Cube tokenizer~\cite{bhat2025cube}, which performs well on our data.

\subsection{1D and 2D Modalities}
\label{sec:1d2d_modalities}

To enable \modelname to learn the connection between 1D, 2D and 3D modalities, we include 8 multi-view tokenized 2D modalities and three 1D modalities. These are \textit{RGB} images, \textit{depth} and \textit{surface normals} (providing 2.5D information), \textit{canny edges} \cite{cannycomputational}, \textit{masks} (allowing the model to distinguish objects from their background), \textit{global DINOv2} \cite{oquab2023dinov2} \textit{features}, and \textit{dense CLIP} \cite{radford2021clip} and \textit{DINOv2} \cite{oquab2023dinov2} \textit{feature maps} (last three being useful to distill strong 2D features into \modelname). We also take non-tokenized \textit{Raw RGB} as an input, to facilitate transfer learning and simplify the application of augmentations for real-world adaptation. RGB, depth, normals and masks are obtained by rendering the object from multiple views with Blender~\cite{blender}. 
\begin{wrapfigure}{r}{0.40\linewidth}
    \vspace{-0.5em}
    \centering
    \includegraphics[width=\linewidth]{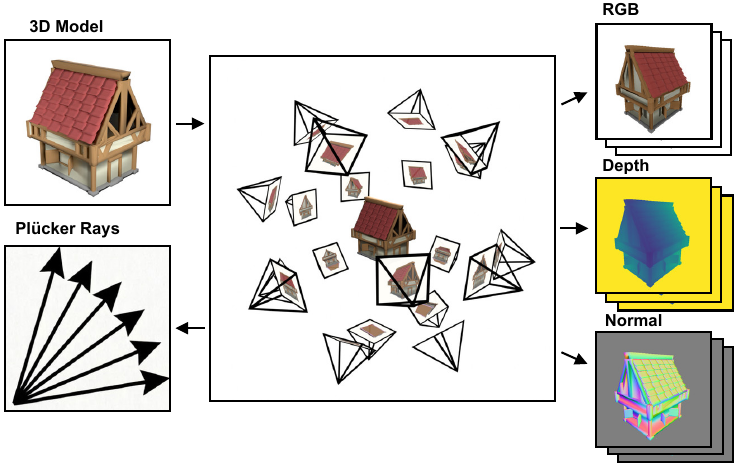}
    \caption{\textbf{Multi-view 2D modalities} are rendered from the grounding mesh modality and further tokenized per view with pretrained modality-specific tokenizers. Plücker rays are extracted from the camera coordinates for use as positional embeddings in training (see \cref{fig:model}).}
    \label{fig:renders_2d}
    \vspace{-1em}
\end{wrapfigure}
From these renders, canny edges are extracted with OpenCV~\cite{opencv_library}, CLIP \cite{radford2021clip} and DINOv2 \cite{oquab2023dinov2} features are extracted from pretrained models, and multi-level 1D \textit{color palettes} are extracted using K-Means++~\cite{arthur2007kmeans} clustering on multi-view pixels. Finally, we include multiple \textit{caption} complexities and \textit{metadata} types for each object to align the learned representation with text, and enable the generation of any modality from text prompts. We use text from MARVEL-40M+~\cite{sinha2025marvel} and Cap3D~\cite{luo2023scalable,luo2024view}.\looseness=-1

We tokenize \textit{RGB} and \textit{depth} with COSMOS~\cite{agarwal2025cosmos} and use the ViT-based \cite{dosovitskiy2020image} VQ-VAEs from 4M \cite{4m21} to tokenize \textit{surface normals}, \textit{masks}, \textit{canny edges}, and \textit{dense feature maps}. Lastly, we tokenize \textit{global DINOv2} with a Bottleneck MLP~\cite{bachmann2023scaling}, similarly to \textit{ULIP-2 embeddings}, and 1D modalities with the Llama-2 tokenizer~\cite{touvron2023llama}. Fine-tuning is required to align the pre-trained tokenizers for surface normals and masks with our data; more details on this and all 1D/2D tokenizers are in \cref{supp:tokenizer_training}.

\section{Modeling}
\label{sec:modeling}
\vspace{-0.7em}

To perform joint learning on 1D, 2D and 3D modalities, we optimize \modelname with the multimodal masked modeling objective introduced in 4M~\cite{4m,4m21}. Following prior work~\cite{4m21,lu2023unifiedio}, we represent each modality as a set of discrete tokens using modality-specific tokenizers. 
This enables any-to-any prediction among a diverse set of 1D, 2D and 3D modalities, thereby enabling a range of capabilities such as single or multi-view 2D to 3D generation, \gls{nvs} between any modalities, generation from text, and any other combination of conditioning and target modalities (\cref{fig:gen_fig}).

\textbf{Dataset:} We train \modelname on a 1M-object subset of Objaverse-XL \cite{Deitke2023ObjaverseXLAU}, the largest publicly available 3D mesh dataset. While this dataset has a small number of samples in comparison to the datasets used to train \glspl{fm} on 1D and 2D modalities, the wide range of modalities and heavy masking used allows us to train a billion parameter model with only this data. We provide more details about the dataset and modality creation procedure in \cref{supp:pseudolabeling_modalities}.

\begin{figure}[t]
\centering
  \centering  
  \includegraphics[width=0.9\linewidth]{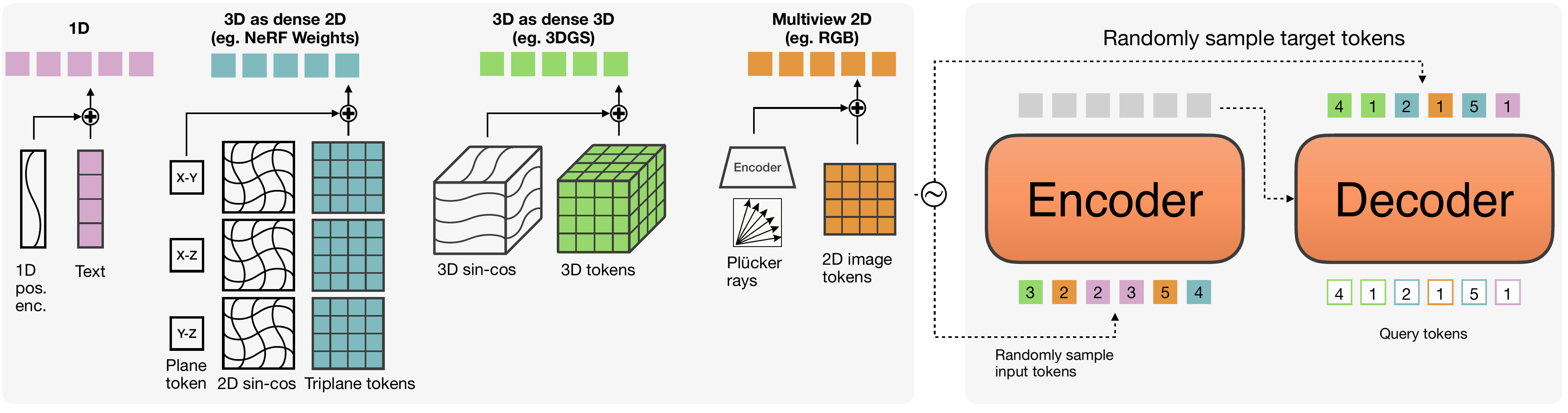}
  \caption{\textbf{The \modelname Model:} \textbf{Left:} We augment the tokenized modalities with a positional embedding corresponding to their structure. We use 2D sin-cos embeddings for 3D modalities cast as dense 2D, 3D sin-cos embeddings for 3D modalities cast as dense 3D, and encoded Plücker rays for multi-view 2D modalities. \textbf{Right:} \modelname is a Transformer that we train on the masked modeling objective introduced in 4M~\cite{4m}. A small subset of the tokens from all modalities is sampled as the context the transformer uses to predict a different random subset of tokens from all modalities.}
  \label{fig:model}

\vspace{-1em}
\end{figure}

\textbf{Model:} We employ a Transformer-based encoder-decoder \cite{vaswani2017attention} architecture to learn joint prediction of tokens across modalities similar to 4M~\cite{4m} (\cref{fig:model}).
The only modality-specific information provided to \modelname is per-modality positional encoding of tokens. As the model needs both to distinguish between different views of the multi-view 2D modalities, and learn their relationship to the 3D modalities, we use a learned projection of the Plücker rays \cite{plucker1828analytisch} corresponding to the camera used to generate a given token image patch \cite{zhang2024raydiffusion}.
We use 3D sine-cosine embeddings, a natural extension of the standard handling of dense image-like modalities \cite{dosovitskiy2020image}, to encode the position of tokens for dense 3D modalities such as \glspl{udf}. 2D sine-cosine embeddings are used for triplane-based 3D modalities, with a per-plane token learned to differentiate. Since mesh and ULIP-2 \cite{xue2024ulip2} tokens are not spatially organized, we use learned positional embeddings. For 1D modalities, we use standard 1D sine-cosine embeddings \cite{vaswani2017attention}. Each modality also learns a modality-specific embedding as a unique identifier of a token's data class. Various other components of the standard Transformer architecture were modified to improve training performance and efficiency, detailed in \cref{supp:model}.

\textbf{Data sampling:} Several modalities require large token counts relative to previous multimodal masked modeling works \cite{4m,4m21}, due to either the presence of multi-view data or of complex modalities that require higher token counts for high-fidelity compression. When training, we strongly mask our data, keeping approximately 2\% of all tokens as encoder inputs and decoder targets. This combination of a diverse range of modalities and heavy masking would result in key joint learning tasks being observed infrequently by \modelname under a naive random sampling scheme. To mitigate this issue, we employ a wide range of sampling mixes to cover key tasks such as RGB to 3D and novel view 2D synthesis. We provide a complete description of the sampling approaches in \cref{supp:data_sampling}.

\textbf{Training:} \modelname is a 1B parameter model and was trained for 1T tokens, with 512 target tokens being predicted from 512 conditioning tokens for each step. We use a \gls{wsd} scheduler~\cite{dremov2025training} for the learning rate, with hyperparameters transferred from a small-scale proxy optimized with $\mu$P~\cite{yang2021tuning}. Please refer to \cref{supp:training} for the full training details.

\section{Multimodal Generative Capabilities}

\begin{figure}[t]
  \centering  
  \includegraphics[width=0.8\textwidth]{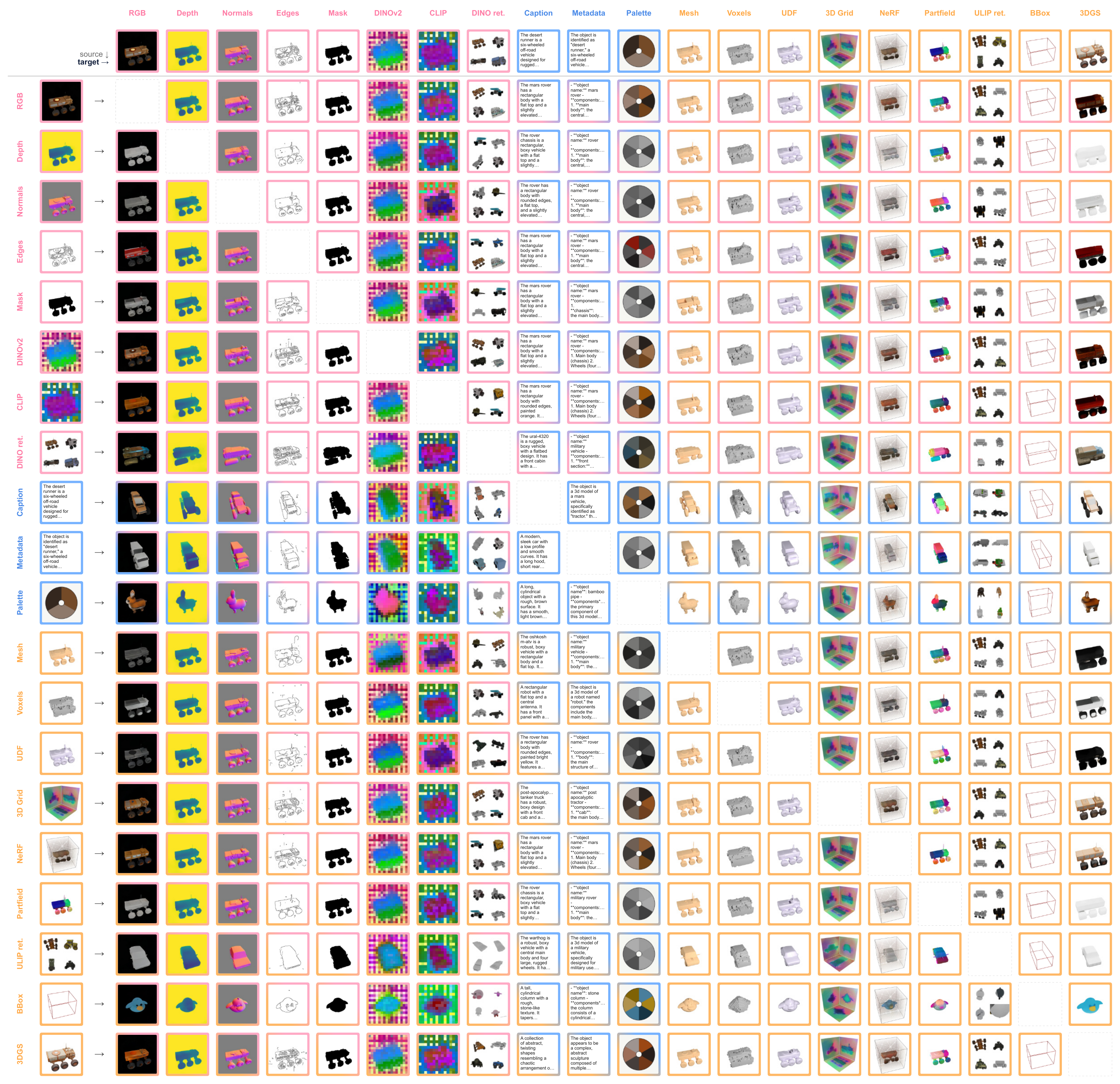}
  \caption{\textbf{Any-to-any generation:} \textbf{\modelname} can generate \textbf{any} modality of \textbf{any} dimensionality from \textbf{any other} modality of \textbf{any} dimensionality, 1D, multi-view 2D or 3D, with a high degree of cross-modal consistency. This enables all $n^2$ input-to-output tasks of the $n$ modalities to be performed with a single model. See an interactive, detailed version of this figure on our \textcolor{blue}{\href{https://omnidimm.epfl.ch/\#generation-any-to-any}{project page}}.
  }
  \label{fig:any2any}
  \vspace{-1.5em}
\end{figure}

\modelname can generate all modalities from a given input modality (\cref{fig:any2any}), where both inputs and outputs for 2D modalities can be single- or multi-view. This enables us to perform several standard tasks, such as \gls{nvs} and 3D generation, out of the box, while also performing other generations, such as voxel to \gls{nerf}, that existing models are not capable of.

\subsection{Novel View Synthesis and 3D Generation}
\label{sec:nvs_3dgen}

\begin{table*}[t]
    \centering
    \small
    \setlength{\tabcolsep}{4pt}
    \renewcommand{\arraystretch}{0.94}
    \resizebox{0.9\textwidth}{!}{
        \begin{tabular}{@{}llccccccc@{}}
            \toprule
            \multicolumn{9}{c}{\textbf{\textcolor{opink}{Novel View Synthesis}}} \\
            \midrule
            Dataset & Method 
            & PSNR $\uparrow$ 
            & LPIPS $\downarrow$ 
            & SSIM $\uparrow$ 
            & MS-SSIM $\uparrow$ 
            & FD\textsubscript{incep} $\downarrow$ 
            & FD\textsubscript{DINOv2} $\downarrow$ 
            & KD\textsubscript{DINOv2} $\downarrow$ \\
            \midrule
            \multirow{4}{*}{GSO \cite{gso}}
            & Ouroboros \cite{wen2024ouroboros3d} & 13.660 & 0.271 & 0.757 & 0.666 & 51.398 & 547.244 & 110.432 \\
            & Zero123 \cite{liu2023zero1to3} & 15.262 & 0.239 & \best{0.793} & 0.742 & \best{17.046} & \best{8.633} & \second{0.744} \\
            & \modelname (Ours) & \best{20.966} & \second{0.193} & 0.769 & \best{0.828} & 30.327 & \best{8.633} & \best{0.277} \\
            & \modelname (Ours) (\textit{C}) & \second{20.669} & \best{0.191} & \second{0.770} & \second{0.820} & \second{24.675} & \second{17.218} & 0.999 \\
            \midrule
            \multirow{4}{*}{Objaverse-XL \cite{Deitke2023ObjaverseXLAU}}
            & Ouroboros \cite{wen2024ouroboros3d} & 14.332 & 0.254 & 0.797 & 0.695 & 40.319 & 31.339 & 3.876 \\
            & Zero123 \cite{liu2023zero1to3} & 14.721 & 0.238 & \best{0.816} & 0.746 & \best{13.667} & \second{3.601} & \second{0.361} \\
            & \modelname (Ours) & \second{16.983} & \second{0.186} & 0.788 & \second{0.846} & 18.890 & \second{3.601} & \second{0.361} \\
            & \modelname (Ours) (\textit{C}) & \best{20.013} & \best{0.178} & \second{0.800} & \best{0.851} & \second{15.850} & \best{2.814} & \best{0.205} \\
            \bottomrule
        \end{tabular}
    }

    \vspace{0.3em}

    \resizebox{0.9\textwidth}{!}{
        \begin{tabular}{@{}llccccccc@{}}
            \toprule
            \multicolumn{9}{c}{\textbf{\textcolor{oorange}{3D Generation}}} \\
            \midrule
            Dataset & Method
            & PSNR $\uparrow$
            & LPIPS $\downarrow$
            & SSIM $\uparrow$
            & MS-SSIM $\uparrow$
            & FD\textsubscript{incep} $\downarrow$
            & FD\textsubscript{DINOv2} $\downarrow$
            & KD\textsubscript{DINOv2} $\downarrow$ \\
            \midrule
            \multirow{6}{*}{GSO \cite{gso}}
            & Trellis \cite{xiang2025structured} & 15.552 & 0.254 & 0.766 & 0.691 & \best{16.141} & \second{67.613} & \second{6.435} \\
            & SAM3D \cite{sam3d} & 15.167 & 0.232 & 0.784 & 0.718 & \second{19.320} & \best{17.666} & \best{1.562} \\
            & \modelname (Ours) & \second{16.286} & \second{0.230} & \second{0.787} & \second{0.730} & 45.650 & 76.070 & 7.316 \\
            & \modelname (Ours) (\textit{C}) & \best{17.048} & \best{0.207} & \best{0.801} & \best{0.755} & 43.526 & 74.937 & 6.878 \\
            \arrayrulecolor{gray!75}\cmidrule(lr){2-9}\arrayrulecolor{black}
            & Trellis (\textit{MV}) \cite{xiang2025structured} & \second{16.382} & \second{0.224} & \second{0.782} & \second{0.722} & \best{16.976} & \best{60.219} & \best{5.583} \\
            & \modelname (Ours) (\textit{MV}) & \best{17.054} & \best{0.203} & \best{0.803} & \best{0.759} & \second{46.004} & \second{80.905} & \second{7.676} \\
            \midrule
            \multirow{6}{*}{Objaverse-XL \cite{Deitke2023ObjaverseXLAU}}
            & Trellis \cite{xiang2025structured} & 13.621 & 0.283 & 0.780 & 0.688 & \second{14.033} & 30.038 & 2.149 \\
            & SAM3D \cite{sam3d} & 14.484 & 0.261 & 0.783 & 0.696 & \best{10.407} & \best{13.435} & \best{0.792} \\
            & \modelname (Ours) & \second{14.607} & \second{0.252} & \second{0.787} & \second{0.712} & 22.676 & 17.584 & 1.338 \\
            & \modelname (Ours) (\textit{C}) & \best{15.044} & \best{0.234} & \best{0.796} & \best{0.729} & 20.458 & \second{15.855} & \second{0.988} \\
            \arrayrulecolor{gray!75}\cmidrule(lr){2-9}\arrayrulecolor{black}
            & Trellis (\textit{MV}) \cite{xiang2025structured} & \second{14.087} & \second{0.262} & \second{0.790} & \second{0.708} & \best{14.398} & \second{29.894} & \second{2.058} \\
            & \modelname (Ours) (\textit{MV}) & \best{15.056} & \best{0.232} & \best{0.797} & \best{0.731} & \second{20.906} & \best{16.029} & \best{1.084} \\
            \bottomrule
        \end{tabular}
    }
    \caption{\textbf{Novel view synthesis and 3D generation.} \modelname generally matches or surpasses specialized prior methods for single-image \gls{nvs} and 3D generation, and performs best overall for multi-view 3D generation (\textit{MV}: 6 input images). \textbf{Chained generation.} Using intermediate predictions at inference time (\textit{C}) further improves results: DINOv2 features and normals condition target-view RGB synthesis, while five predicted RGB views condition final \gls{3dgs} generation.}
    \label{tab:nvs_3dgen}
\vspace{-1.3em}
\end{table*}

\modelname supports both \gls{nvs} and direct 3D asset generation from one or more input views, and can condition on arbitrary 2D modalities such as RGB images, feature maps, depth, and normals, either individually or jointly. In both settings, we find that performance benefits not only from the shared multi-modal pretraining of \modelname, but also from richer conditioning at inference time. For fair comparison with prior work, we primarily evaluate in the single-image setting supported by all baselines, while also reporting multi-view results when supported.

\begin{figure}[t]
  \centering  
  \includegraphics[width=\textwidth]{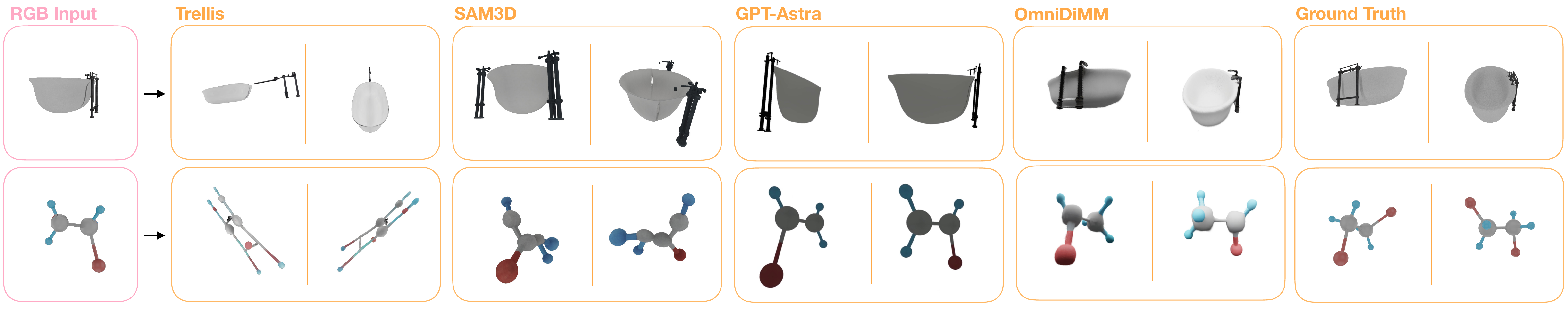}
  \caption{\textbf{Qualitative comparison of 3D generation.} Our model outperforms prior single-view 3D generation methods, especially under ambiguous, self-occluded inputs, while preserving geometric coherence across target views. We compare against Trellis~\cite{xiang2025structured} and SAM3D~\cite{sam3d}, and GPT-6 Astra (Ultra)~\cite{openai_gpt6_astra} which support arbitrary relative-pose generation. GPT-6 Astra fails to generate geometrically accurate 3D from challenging and ambiguous views. See the supplementary for additional qualitative results, and our \textcolor{blue}{\href{https://omnidimm.epfl.ch/\#baselines}{project page}} for an interactive version of this figure.}
  \label{fig:mv3d_comparison}
\vspace{-1.5em}
\end{figure}

For evaluation, we use the GSO~\cite{gso} dataset and a held-out test split of Objaverse-XL~\cite{Deitke2023ObjaverseXLAU}. We follow the same input-view sampling protocol across tasks, using six random conditioning and target camera poses that include both informative and challenging views, rather than restricting evaluation to only favorable viewpoints. As shown in \cref{fig:mv3d_comparison,tab:nvs_3dgen}, \modelname matches or outperforms existing methods on most metrics for both \gls{nvs} and 3D generation. For 3D generation, we additionally compare multi-view conditioning, where \modelname achieves the strongest overall results.

\subsection{Any-to-Any Generation and Retrieval Capabilities}
\label{sec:generation}

\begin{figure}[t]
  \centering  
  \includegraphics[width=0.95\textwidth]{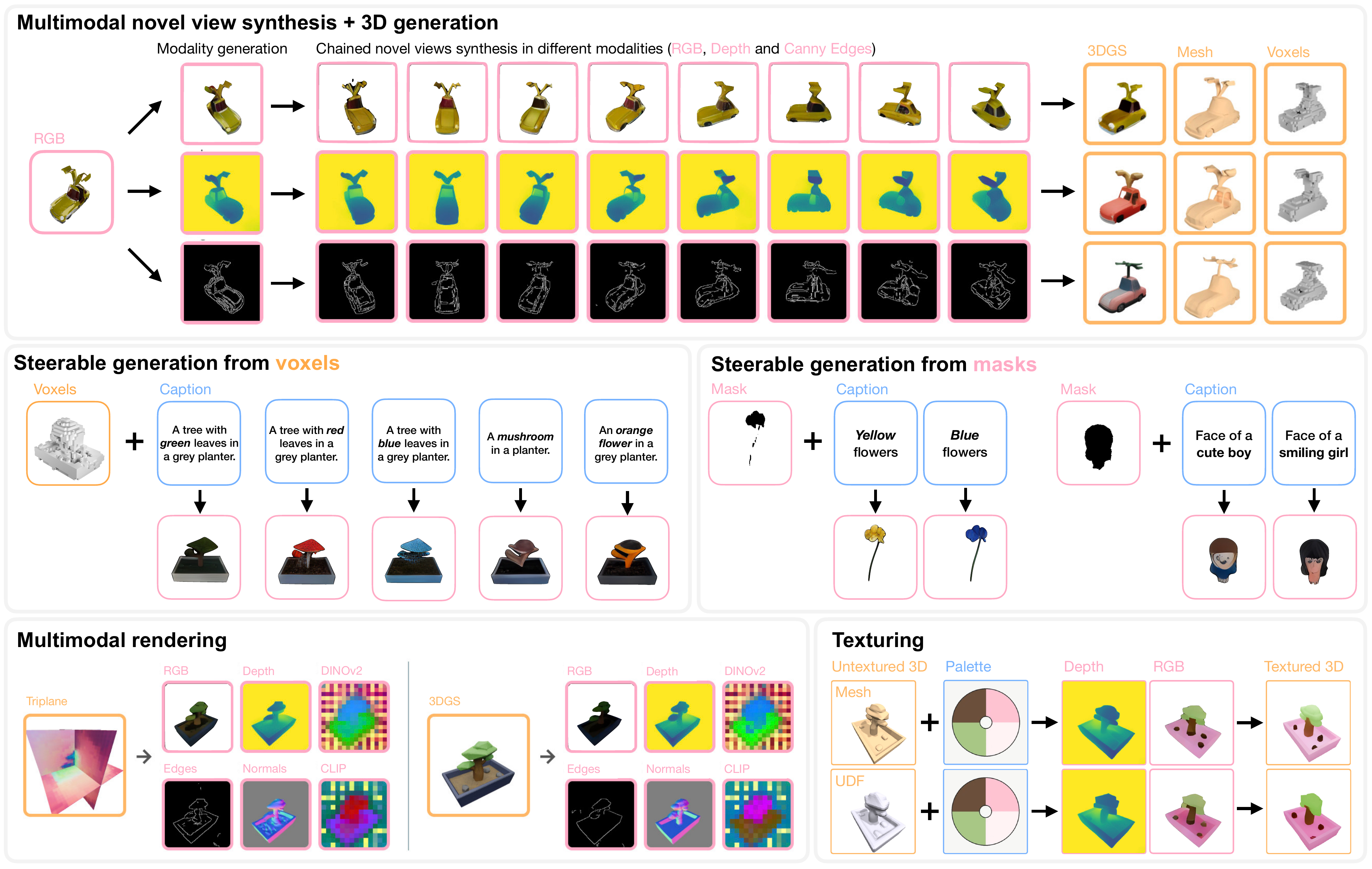}
  \caption{\textbf{Capabilities enabled by any-to-any modeling.} \modelname is natively capable of completing a diverse array of tasks due to the any-to-any training approach. \textbf{Top:} \gls{nvs} can be performed with any 2D modality, and any of these chains of novel views can be used to predict 3D modalities. \textbf{Middle:} Our model can up-sample low-information 2D (masks) and 3D (voxels) inputs steered by text, enabled by the caption modality of our model. \textbf{Bottom left:} Our model can render any 2D modality from 3D models without requiring explicit rendering equations. \textbf{Bottom right:} Our model can texture 3D models by predicting textured modalities jointly conditioned on an untextured 3D modality and a texture to be applied. See interactive versions of these figures on our \textcolor{blue}{\href{https://omnidimm.epfl.ch/\#capabilities}{project page}}.}
  \label{fig:gen_fig}
\vspace{-1em}
\end{figure}

\begin{figure}[htbp]
  \centering  
  \includegraphics[width=0.95\textwidth]{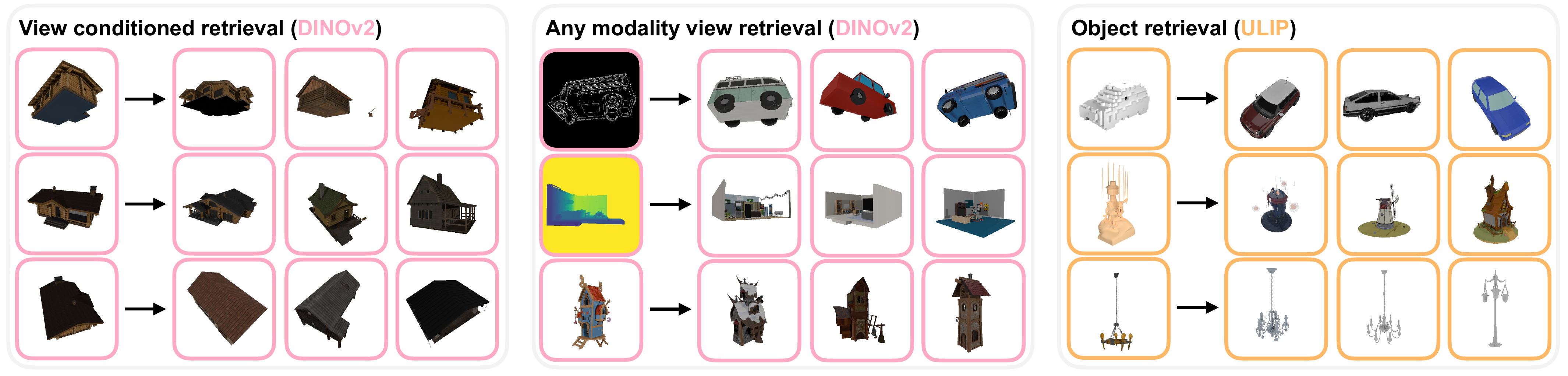}
  \vspace{-1em}
  \caption{\textbf{Retrieval with \modelname} across any modality of any dimensionality by predicting and matching global embeddings. \textbf{Left:} Global DINOv2 embeddings are strongly correlated with camera pose, enabling view-aligned retrieval. \textbf{Middle:} Retrieval can be done using any modality due to our model's any-to-any prediction capabilities. The strong view correlation of global DINOv2 embeddings still holds across modalities. \textbf{Right:} Retrieval with ULIP embeddings correlates with the geometric structure of objects and so can be used to perform view-independent retrieval.}
  \label{fig:retrieval}
  \vspace{-1em}
\end{figure}

As \modelname was trained with an any-to-any token prediction objective, it is capable of predicting \textit{any} 1D, 2D or 3D modality from \textit{any} other modality, without constraints. This enables our model to natively perform many tasks out of the box (\cref{fig:gen_fig}) that would otherwise either require specialized handling, such as rendering and texturing, or would be too costly for specialized models to be trained for, such as \gls{nvs} in depth or edge image space. As we use text captions as a modality, \modelname can also steer generation of high quality textured samples from low resolution conditioning modalities in 2D and 3D.

\modelname can also perform \textbf{retrieval} by predicting global DINOv2 or ULIP embeddings for a given input and matching against a pre-existing or similarly generated retrieval set by minimizing cosine distance. Importantly, this retrieval can be performed between \textit{any} modality of \textit{any} dimensionality. As shown in \cref{fig:retrieval} we find that both embeddings are useful for different retrieval targets; global DINOv2 embeddings are effective at retrieving similar views of 2D modalities with related semantic meaning, while ULIP is effective for matching full object geometric characteristics.

\subsection{Chaining}
\label{sec:chaining}
\vspace{-0.3em}
The any-to-any design of \modelname enables inference-time chaining through intermediate modalities. During inference, instead of directly generating a target ($\mathcal{T}$) from the provided input ($\mathcal{I}$), we generate intermediate outputs ($\mathcal{O}_i$) from the model and add them as additional conditioning to the model for generating the target. Specifically:
\begin{equation}
\text{\textbf{Direct:}}\; \mathcal{I} \rightarrow \mathcal{T}
\quad \big| \quad
\text{\textbf{Chained:}}\; \mathcal{I} \rightarrow \mathcal{O}_1
\;\text{then}\; \mathcal{I} \cup \{\mathcal{O}_i\}_{i=1}^{j} \rightarrow \mathcal{O}_{j+1}
\;\text{then}\; \mathcal{I} \cup \{\mathcal{O}_i\}_{i=1}^{N} \rightarrow \mathcal{T}
\end{equation}
The intermediate outputs ($\mathcal{O}_i$) can be a view of any multi-view 2D modality (\eg, RGB or DINOv2) or any other modality (\eg, voxels or text). 
For \gls{nvs}, we find that first predicting DINOv2~\cite{oquab2023dinov2} feature maps and surface normals before generating the target RGB view produces better results as shown in \cref{tab:nvs_3dgen}. For 3D generation, we similarly find that first predicting additional RGB views and then using them as extra conditioning improves the quality of the generated 3D assets (see \cref{tab:nvs_3dgen,fig:chaining_quals}).

Chaining also enables the generation of high-complexity modalities such as \gls{3dgs} from low-complexity modalities such as text and voxels. We find that chaining through intermediate 2D modalities provides guidance that enables our model to effectively answer these under-constrained tasks that it can struggle to perform through direct prediction.

\subsection{Analysis}

\begin{table}[t]
    \centering
    \caption{\textbf{Robustness to unposed and non-canonical inputs.} We progressively relax the canonical input assumptions of \modelname using predicted pose, scale/shift normalization, and camera roll. The small gap between ground-truth and predicted-pose performance on both Objaverse-XL and the out-of-distribution GSO dataset demonstrates \modelname's robustness to in-the-wild images.}
    \label{tab:pose_prediction_eval_main}
    \resizebox{0.9\textwidth}{!}{
        \begin{tabular}{@{}llccccccc@{}}
            \toprule
            Dataset & Method
            & PSNR $\uparrow$
            & LPIPS $\downarrow$
            & SSIM $\uparrow$
            & MS-SSIM $\uparrow$
            & FD\textsubscript{Incep} $\downarrow$
            & FD\textsubscript{DINOv2} $\downarrow$
            & KD\textsubscript{DINOv2} $\downarrow$ \\
            \midrule

            \multirow{3}{*}{Objaverse-XL (2k)}
            & GT pose
            & 20.113 & 0.188 & 0.716 & 0.840
            & 18.821 & 14.058 & 1.597 \\

            & Predicted pose (pose-flow)
            & 19.652 & 0.197 & 0.705 & 0.826
            & 19.010 & 14.401 & 1.646 \\

            & + Normalized (pred scale/shift)
            & 17.934 & 0.251 & 0.504 & 0.742
            & 22.930 & 46.989 & 7.463 \\

            \midrule

            \multirow{5}{*}{GSO \cite{gso}}
            & GT pose
            & 21.945 & 0.203 & 0.683 & 0.808
            & 26.551 & 26.250 & 2.834 \\

            & Predicted pose (pose-flow)
            & 21.642 & 0.209 & 0.674 & 0.798
            & 26.721 & 26.497 & 2.916 \\

            & + Normalized (pred scale/shift)
            & 20.201 & 0.244 & 0.517 & 0.744
            & 30.625 & 48.290 & 8.535 \\

            & + Arbitrary roll (pred un-roll)
            & 18.509 & 0.298 & 0.487 & 0.680
            & 34.702 & 46.778 & 8.038 \\

            \bottomrule
        \end{tabular}
    }
    \vspace{-1.0em}
\end{table}

\begin{wraptable}{r}{0.45\textwidth}
    \vspace{-1.5em}
    \centering
    \small
    \setlength{\tabcolsep}{4pt}
    \renewcommand{\arraystretch}{0.97}
    \resizebox{\linewidth}{!}{%
        \begin{tabular}{@{}lcccc@{}}
            \toprule
            Method & PSNR $\uparrow$ & LPIPS $\downarrow$ & SSIM $\uparrow$ & MS-SSIM $\uparrow$ \\
            \midrule
            2D Only (500B tok)       & 22.911          & 0.152          & 0.783          & 0.833          \\
            \modelname{} (500B tok)  & \second{23.739} & \second{0.126} & \second{0.816} & \second{0.857} \\
            \modelname{} (1T tok)    & \best{24.151}   & \best{0.121}   & \best{0.819}   & \best{0.864}   \\
            \bottomrule
        \end{tabular}
    }
    \caption{\textbf{Ablation on modalities.} \modelname trained on all modalities outperforms a model trained without 3D modalities on \gls{nvs}. Parentheses denote training tokens.}
    \label{tab:2donly_ablation}
    \vspace{-1em}
\end{wraptable}
\textbf{Joint 1D-2D-3D training:} In order to identify the benefits of joint training across 1D, 2D and 3D modalities, we perform a compute-matched ablation trained only on 1D and 2D modalities. For comparison, we test the performance of both models on a 2D task, \gls{nvs}. 
As shown in \cref{tab:2donly_ablation}, we find that joint training with all modalities outperforms training without 3D modalities, demonstrating the benefit of joint 1D-2D-3D multimodal training.

\textbf{In-the-wild performance:} \modelname can generalize to unposed inputs with only minimal performance degradation by utilizing a learned pose estimator, despite training only on posed images (see \cref{supp:in-the-wild} and \cref{tab:pose_prediction_eval_main}).

\section{Transfer Learning}
\label{sec:transfer}

We demonstrate the benefits of pretraining on a range of 2D and 3D modalities by transferring the pretrained encoder to three downstream tasks: grasp prediction and object pose estimation below, and object classification in \cref{supp:transfer}.
To adapt \modelname, we finetune the pretrained encoder using \gls{lora} \cite{hu2022lora} and attach task-specific heads trained from scratch. 
We employ an optimizer with layer decay to ensure the effective learning rate is higher in the later layers. Further training details are provided in \cref{supp:transfer}.

\begin{figure}[t]
    \begin{minipage}[t]{0.56\linewidth}
        \centering
        \vspace{0pt}
        \resizebox{\linewidth}{!}{%
            \begin{tabular}{lcccc}
                \toprule
                Method & {Suc.6 $\uparrow$} & {Suc.1 $\uparrow$} & {Pen. $\downarrow$} & {Div $\uparrow$}\\
                \midrule
                UniDexGrasp~\cite{xu2023unidexgrasp} & 23.7 & 65.5 & 24.5 & 0.14 \\
                GraspTTA~\cite{grasptta} & 21.0 & 65.3 & 21.2 & 0.10 \\
                SceneDiffuser~\cite{scenediffuser} & 28.3 & 74.8 & 25.1 & 0.15 \\
                UGG~\cite{lu2023ugg} & 46.0 & 83.2 & 24.5 & 0.14 \\
                DGA~\cite{zhong2025dexgrasp} & 54.8 & 90.8 & 18.9 & \textbf{0.25} \\
                DGA w/ LLM~\cite{zhong2025dexgrasp} & 53.1 & 91.2 & 18.8 & 0.23 \\
                \midrule
                \modelname (Ours) w/ standard diffusion sampling & 3.6 & 83.9 & \textbf{13.2} & 0.11 \\
                \modelname (Ours) w/ physics-guided sampling~\cite{zhong2025dexgrasp} & \textbf{83.3} & \textbf{96.7} & 15.9 & 0.16 \\
                \bottomrule
            \end{tabular}%
        }
    \end{minipage}
    \centering
    \iflatexml
    \begin{minipage}[t]{0.42\linewidth}
        \centering
        \includegraphics[width=\linewidth]{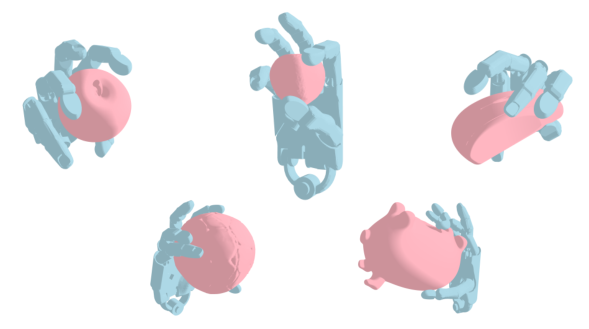}
    \end{minipage}
    \else
    \begin{minipage}[t]{0.42\linewidth}
        \centering
        \vspace{-8pt}
        \begin{minipage}{0.31\linewidth}
            \centering
            \includegraphics[width=0.68\linewidth]{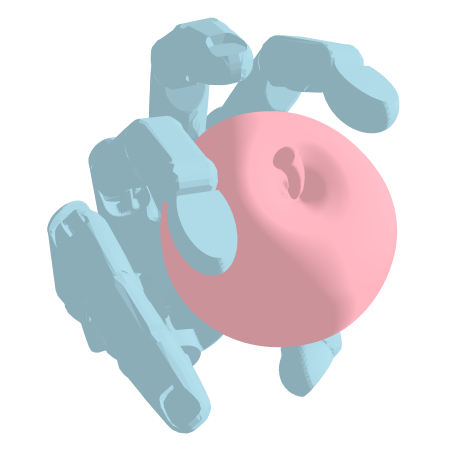}
        \end{minipage}
        \begin{minipage}{0.31\linewidth}
            \centering
            \includegraphics[width=0.68\linewidth]{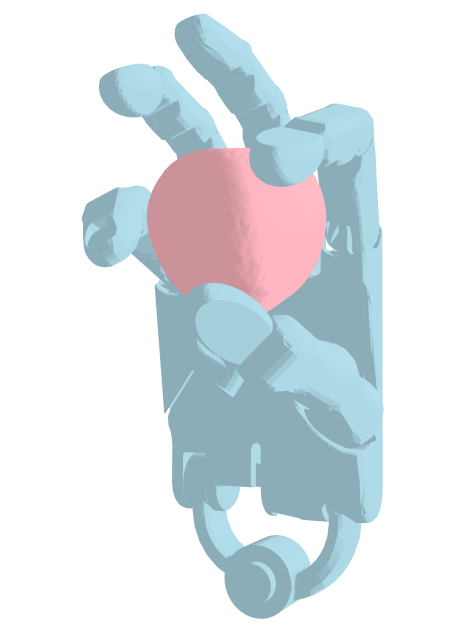}
        \end{minipage}
        \begin{minipage}{0.31\linewidth}
            \centering
            \includegraphics[width=0.68\linewidth]{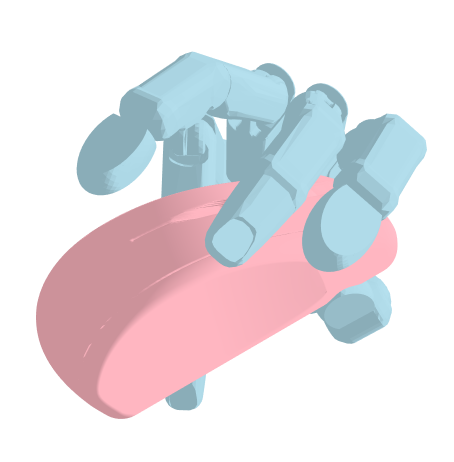}
        \end{minipage}

        \vspace{-4pt}
        \hspace{0.06\linewidth}%
        \begin{minipage}{0.31\linewidth}
            \centering
            \includegraphics[width=0.68\linewidth]{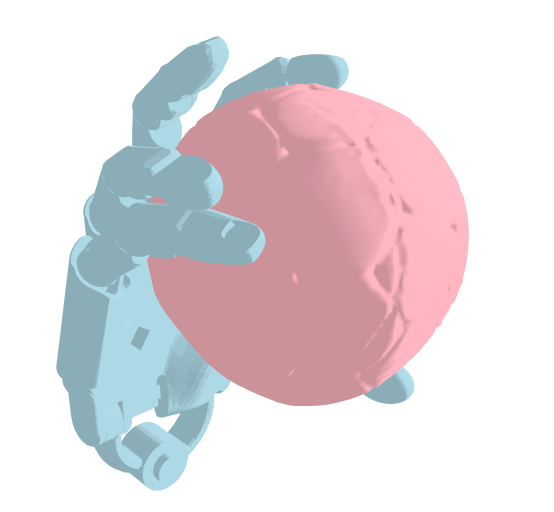}
        \end{minipage}
        \begin{minipage}{0.31\linewidth}
            \centering
            \includegraphics[width=0.68\linewidth]{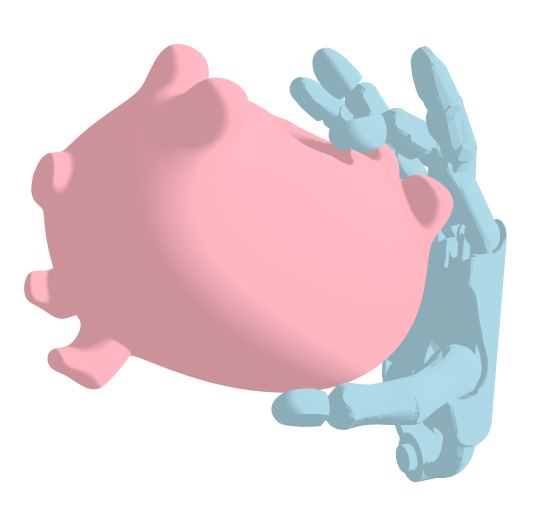}
        \end{minipage}
    \end{minipage}
    \fi
    \caption{\textbf{Grasp prediction.}
    \textit{Left:} \modelname shows strong transfer performance on MultiDex~\cite{gendexgrasp-multidex}, including grasp success rates (Suc.6 and Suc.1), maximum penetration, and diversity.
    A grasp is successful if perturbations displace the object by $\leq$2 cm in at least one axis-aligned direction (Suc.1) or in all six directions (Suc.6).
    \textit{Right:} sample grasp predictions. We compute these metrics by simulating the predicted grasps in IsaacGym~\cite{makoviychuk2021isaac}.
    }
    \label{fig:grasp_prediction}
    \vspace{-2em}
\end{figure}

\textbf{Grasp prediction:} We evaluate \modelname on predicting physically plausible and stable grasps. We adapt the DexGrasp Anything model \cite{zhong2025dexgrasp} and replace the Point Transformer \cite{zhao2021point} encoder while keeping the diffusion-based head that predicts ShadowHand parameters. We use raw RGB images as input and train the model end-to-end using the physics-aware losses of DexGrasp Anything \cite{zhong2025dexgrasp}. 
As shown in \cref{fig:grasp_prediction}, \modelname can be used to predict successful grasps for objects with varied shapes, sizes, and from different approaching directions.

\clearpage

\iflatexml\begin{figure}[t]\else\begin{wrapfigure}[18]{r}{0.44\linewidth}\fi
    \vspace{-1em}
    \centering
    \begin{minipage}[t]{\linewidth}
        \centering
        \resizebox{\linewidth}{!}{
            \begin{tabular}{lccc}
            \toprule
             Method & NOCS MAE $\downarrow$ & NOCS PSNR $\uparrow$ & Mask IoU $\uparrow$ \\
             \midrule
             NOCS \cite{wang2019normalizedobjectcoordinatespace}
                & 0.121 & 16.345 & 86.10 \\
             \midrule
             {\color{gray}OmniNOCS (zero-shot)}
             \cite{krishnan2024omninocsunifiednocsdataset}
                & {\color{gray}0.107}
                & {\color{gray}18.527}
                & {\color{gray}89.03} \\
             \midrule
             \modelname (Ours)
                & \textbf{0.018}
                & \textbf{27.315}
                & \textbf{94.4} \\
             \bottomrule
            \end{tabular}
        }

        \iflatexml
        \vspace{0.6em}
        \includegraphics[width=\linewidth]{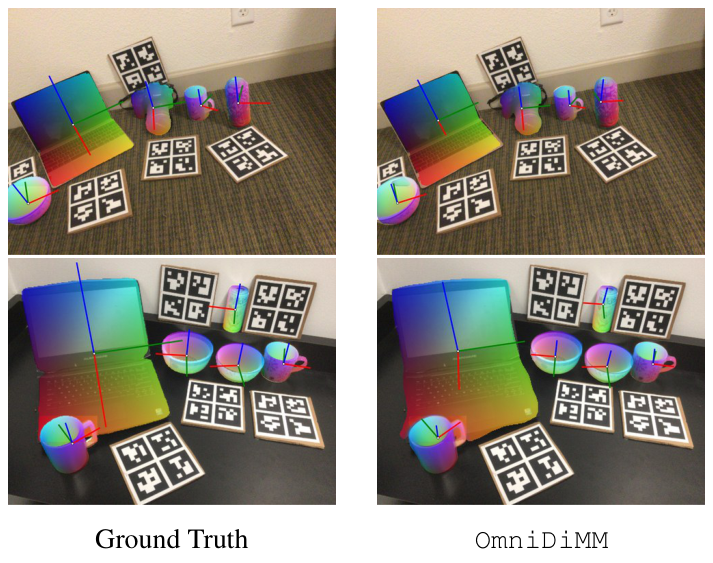}

        \else
        \vspace{0.6em}

        \begin{minipage}[b]{0.47\linewidth}
            \centering
            \includegraphics[
                width=\linewidth
            ]{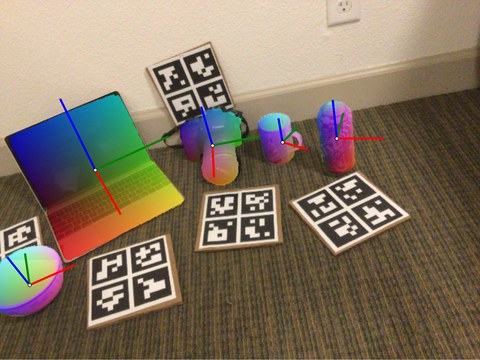}%
            \hfill
            \includegraphics[
                width=\linewidth
            ]{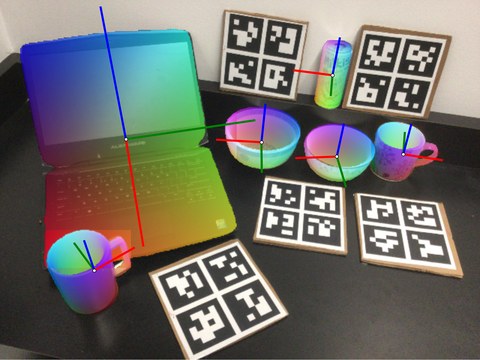}%

            {\centering\scriptsize Ground Truth}
        \end{minipage}%
        \hfill
        \begin{minipage}[b]{0.47\linewidth}
            \centering
            \includegraphics[
                width=\linewidth
            ]{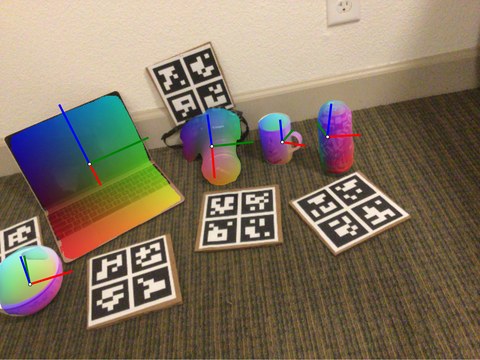}
            \hfill
            \includegraphics[
                width=\linewidth
            ]{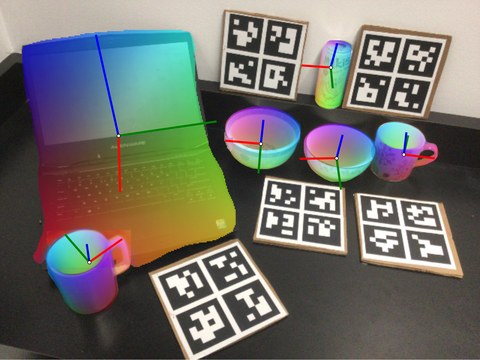}

            {\centering\scriptsize \modelname}
        \end{minipage}
        \fi

        \makeatletter\def\@captype{figure}\makeatother
        \caption{
            \textbf{NOCS Estimation.}
            Comparison of transfer performance on NOCS-Real275
            \textit{(top)} and qualitative examples \textit{(bottom)}.
        }
        \label{fig:nocs_qual}

    \end{minipage}
\iflatexml\end{figure}\else\end{wrapfigure}\fi

\textbf{3D pose prediction: }To demonstrate the applicability of \modelname to single-view 3D tasks, we adapt it to category-level pose estimation via \gls{nocs}~\cite{wang2019normalizedobjectcoordinatespace}. This task maps observed 2D pixels to a canonical 3D representation, explicitly testing the model's ability to relate a 2D view to its underlying 3D geometry. We attach the prediction head from OmniNOCS~\cite{krishnan2024omninocsunifiednocsdataset} to our pretrained encoder, which predicts \gls{nocs} and segmentation masks from the raw RGB input. As shown in \cref{fig:nocs_qual} (top), \modelname substantially outperforms the \gls{nocs} baseline \cite{wang2019normalizedobjectcoordinatespace}. 
\cref{fig:nocs_qual} illustrates that using the \modelname backbone, one can accurately infer both 3D canonical coordinates and instance masks from diverse 2D observations.

Additional transfer tasks, detailed results, and implementation details for all transfer tasks are reported in \cref{supp:transfer}.

\section{Limitations and Discussion}
 \vspace{-3pt}
\modelname is a large-scale any-to-any \gls{fm} capable of processing and generating data across a diverse range of 20 modalities, spanning 1D, 2D, and 3D. To achieve such levels of multi-modality, we unify all input sources through tokenization \cite{van2017neural,devlin-etal-2019-bert,esser2020taming}, which enables abstracting away certain modality-specific format nuances \cite{4m,4m21,lu2023unifiedio,lu2023uio2,reed2022gato,wang2022ofa,xie2024showo,xie2025showo2}. We build upon existing tokenizers \cite{agarwal2025cosmos,4m,4m21,touvron2023llama} for 1D and 2D modalities, and propose novel solutions to tokenize complex 3D representations such as \gls{nerf} weights, \glspl{udf}, and \glspl{3dgs}. We demonstrate that the joint masked modeling pretraining used for \modelname can effectively unify all the modalities into one model and enable any-to-any generation tasks. Below, we discuss the limitations of our current model and future work to rectify these limitations.

\textbf{Data scale and uniformity:} While our any-to-any learning objective enabled training a strong model on only 1M samples, multimodal models in 1D and 2D domains are trained on orders of magnitude more data. As 3D data availability, and methods for extracting 3D priors from large-scale 2D data, improve, we expect further improvements in our model. In addition, it is reasonable to speculate that 3D data may not need to scale at the same rate as the more abundant 1D and 2D modalities. This can be seen as a trade-off between sample complexity and data availability that differs across modalities. Understanding this aspect and developing modeling methods that natively handle non-uniform data across modalities and bootstrap them with each other is interesting. 

\textbf{Tokenization bounds:} Due to the lack of pre-existing tokenization methods for many 3D modalities, we developed our own tokenizers. While these tokenizers perform well, more focused research on improving tokenization for each 3D modality would raise our model's performance ceiling.

\textbf{Pose usage for 2D modalities:} Our model requires the camera pose of 2D modalities as positional embeddings, which adds a complication to multi-view operation from sensors that do not have access to their pose. While this limitation can be mitigated using pose estimation methods (\cref{tab:pose_prediction_eval_main}), fully removing the requirement for known poses at inference time would simplify its use.

\section*{Acknowledgements}
We thank Junru Lin for exploratory work on integrating \modelname with \glspl{vlm}, Joanna Cheng for early implementation of the any-to-any generation pipeline which informed the final approach, and Walid Ait Said for work on any-to-any figure visualization. We also thank Andrei Atanov and Minqiao Ye for help preparing the 2D tokenizer and method figures, and Kunal Singh for valuable feedback on earlier versions of the manuscript and in-the-wild generation implementation.

This work was supported under project IDs \textbf{43} and \textbf{37} as part of the Swiss AI Initiative, through a grant from the ETH Domain and computational resources provided by the Swiss National Supercomputing Centre (CSCS) under the Alps infrastructure. This work has received funding from the Swiss State Secretariat for Education, Research and Innovation (SERI). We also acknowledge the support of DVPS (Horizon Europe grant 101213369), Lambda for supporting this paper through an academic compute grant program, and a gift from Apple. O.B.\ acknowledges travel support from ELISE (GA no 951847) and is supported by CSIC project 202350E080 (ClothIRI).

{
    \small
    \bibliographystyle{plainnat}
    \bibliography{main_camready}
}

\clearpage
\newpage

\input{suppmat_camready}

\end{document}

%% file: suppmat_camready.tex
\setcounter{page}{1}
\appendix

\crefalias{section}{appendix}\crefalias{subsection}{appendix}\crefalias{subsubsection}{appendix}

\section*{\LARGE Appendix}

\startcontents[appendices]
\printcontents[appendices]{l}{1}{\setcounter{tocdepth}{2}}

\newpage

\section{Additional experiments}

\begin{figure}[h!]
  \centering  
  \includegraphics[width=0.9\textwidth]{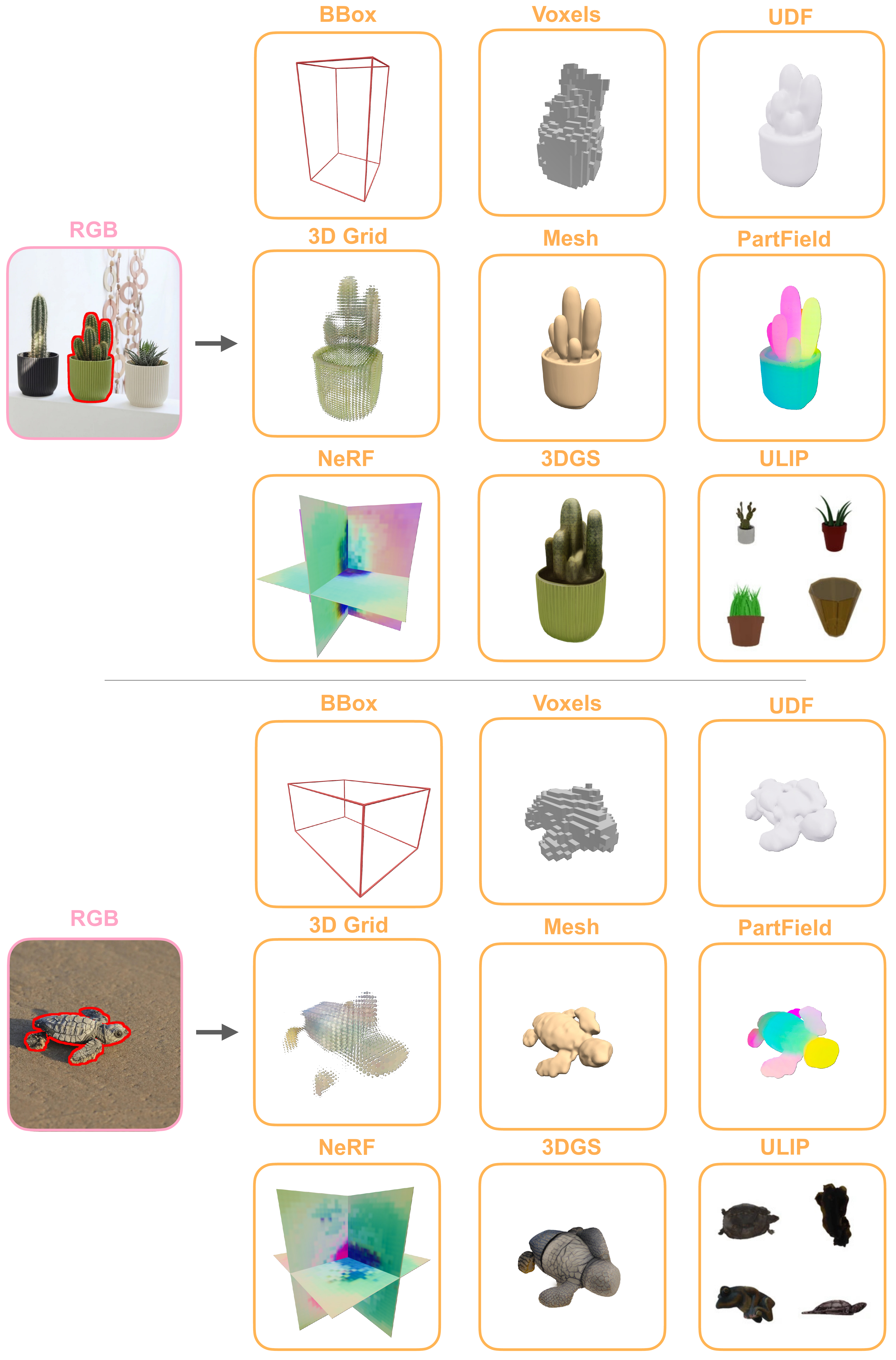}
  \caption{\textbf{Qualitative examples of image-to-3D generation by \modelname on real-world samples.} \modelname can take a single RGB image as input and lift it into any of the 9 3D modalities our model was trained with. Even though our model was only trained on Objaverse-XL data, it can generalise well to real world data with properties not observed in the training data, such as more varied lighting.}
  \label{fig:omnidimm_real_world}
\end{figure}

\newpage

\label{supp:additional_experiments}

\begin{figure}[htbp]
  \centering  
  \includegraphics[width=\textwidth]{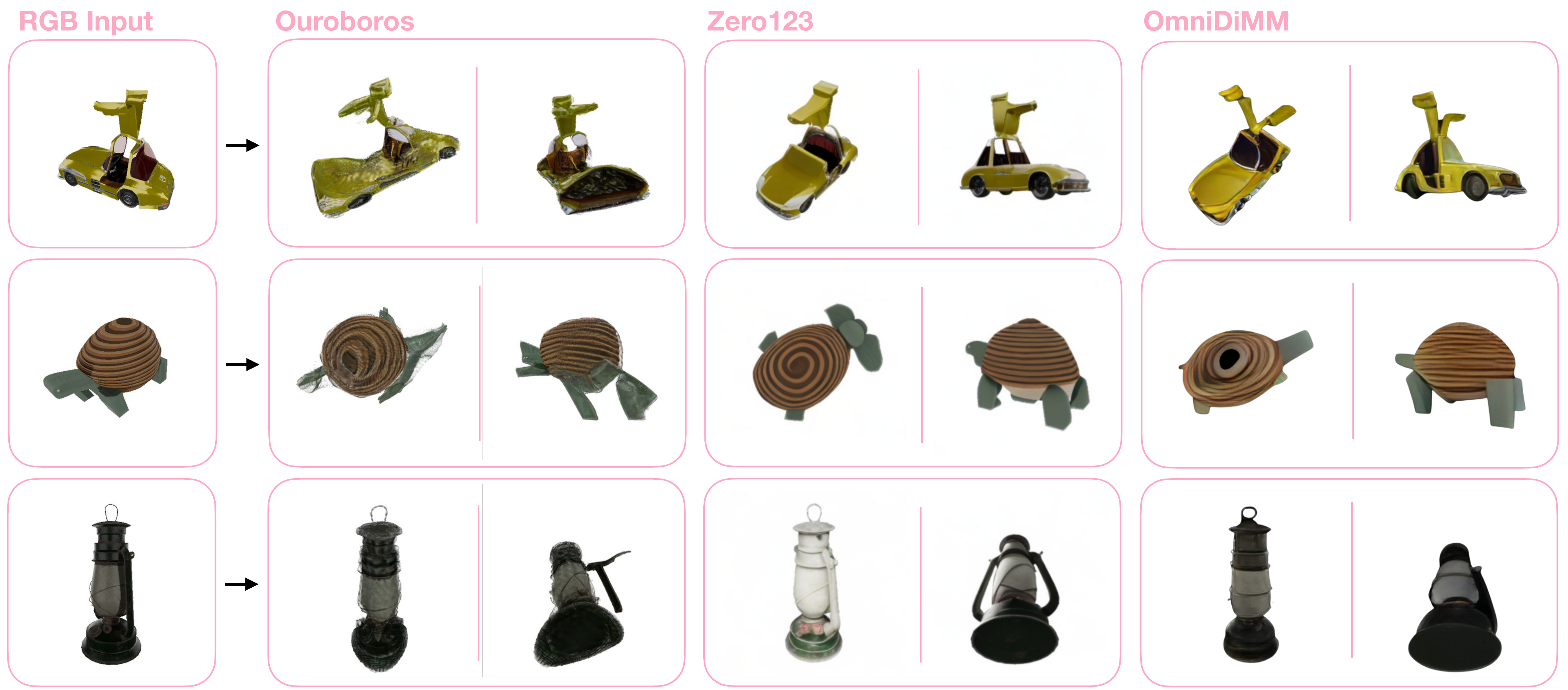}
  \caption{\textbf{Qualitative comparison of novel-view synthesis.} Our model outperforms previous approaches in both novel view synthesis and 3D generation from a single view. In particular, our model greatly outperforms other methods when given challenging views that include a high degree of ambiguity and self-occlusions, maintaining geometric coherence across generated target views. We compare with Zero123~\cite{liu2023zero1to3} and Ouroboros~\cite{wen2024ouroboros3d} as they allow for generation at arbitrary relative poses.}
  \label{fig:nvs_comparison}
\end{figure}

For calculating metrics, we firstly align the predicted objects with the ground truth as they are not aligned for all methods. We then render the predicted and ground-truth 3D objects on both white and black backgrounds and compute metrics for each background subset separately. We do this because we observe differences in the metrics due to background color, potentially stemming from dataset statistics and model biases. As indicated in \cref{supp:1d2dtokenization}, we train \modelname with black backgrounds for the conditioning images, which may explain its improved performance under the black-background evaluation. However, because no comparable information is available for the baselines, we report both settings to account for background color as a potential confounder that could drop the performance of the compared methods. We calculate each metric using six renders of each object, obtained with the same view-sampling technique used for \gls{nvs} and described in \cref{sec:nvs_3dgen}, to ensure that the predictions are consistent from all directions. Qualitative comparison between \modelname and the novel view synthesis baselines, Ouroboros~\cite{wen2024ouroboros3d} and Zero123~\cite{liu2023zero1to3}, \cref{fig:nvs_comparison} shows that the \modelname performs better than the baselines when preserving the geometry and consistency with the provided input image.

\begin{figure}[htbp]
  \centering  
  \includegraphics[width=\textwidth]{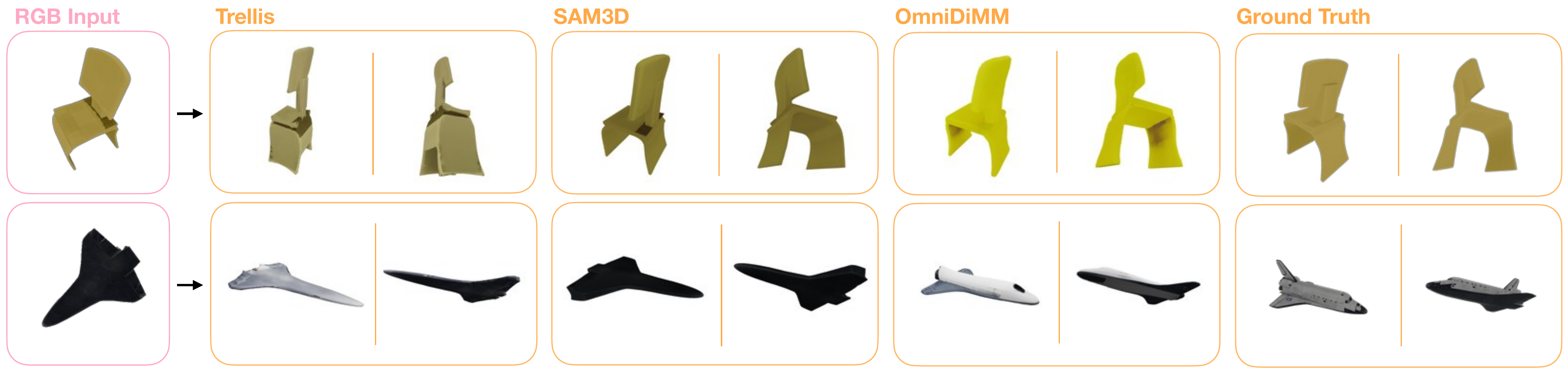}
  \caption{\textbf{Additional qualitative comparisons of 3D generation.} \modelname accurately reconstructs the geometry of the bathtub, including the taps, while the baselines hallucinate objects and produce less accurate generations.}
  \label{fig:3dmm_gen_quals}
\vspace{-1em}
\end{figure}

\begin{figure}[t]
  \centering
  \includegraphics[width=\textwidth]{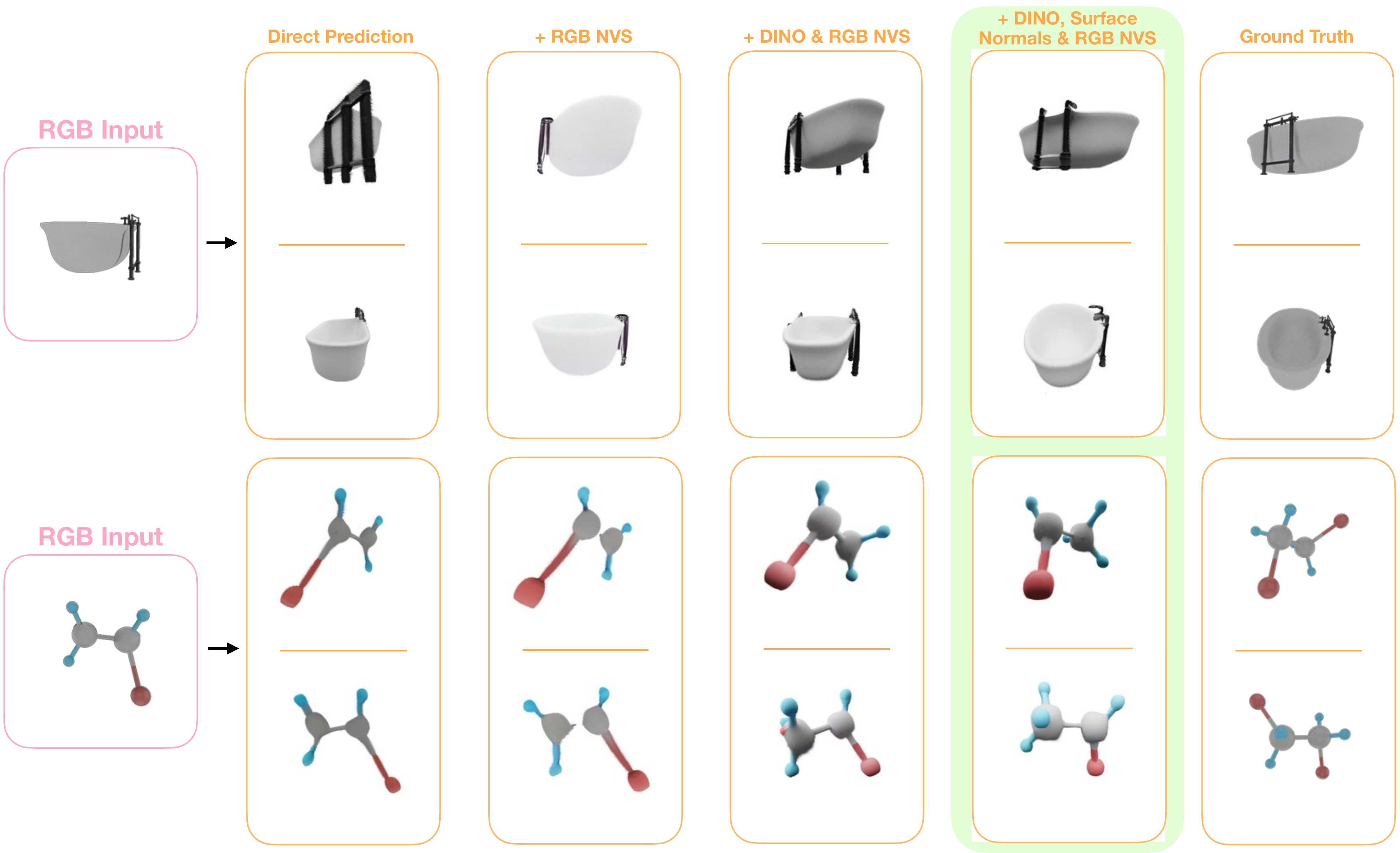}
  \caption{
      \textbf{Qualitative ablation of chaining during prediction.} For 3D generation, we find that leveraging the any-to-any prediction capabilities of \modelname by first generating six diverse novel views of the object and then using them to produce the final 3DGS output significantly outperforms direct 3D generation from a single image. The outputs obtained via chaining contain sharper, finer details and produce more accurate geometries than direct predictions.
  }
  \label{fig:chaining_quals}
\end{figure}

Qualitative comparisons between \modelname and the baselines, SAM3D~\cite{sam3d} and Trellis~\cite{xiang2025structured}, in \cref{fig:mv3d_comparison} and \cref{fig:3dmm_gen_quals} show that \modelname remains more faithful to the input geometry and produces more consistent outputs, while the baselines often struggle with shape and color fidelity. \cref{fig:chaining_quals} shows the qualitative improvement in performance of \gls{3dgs} generations by leveraging intermediate generations via chaining.

\begin{figure}[t]
  \centering  
  \includegraphics[width=\textwidth]{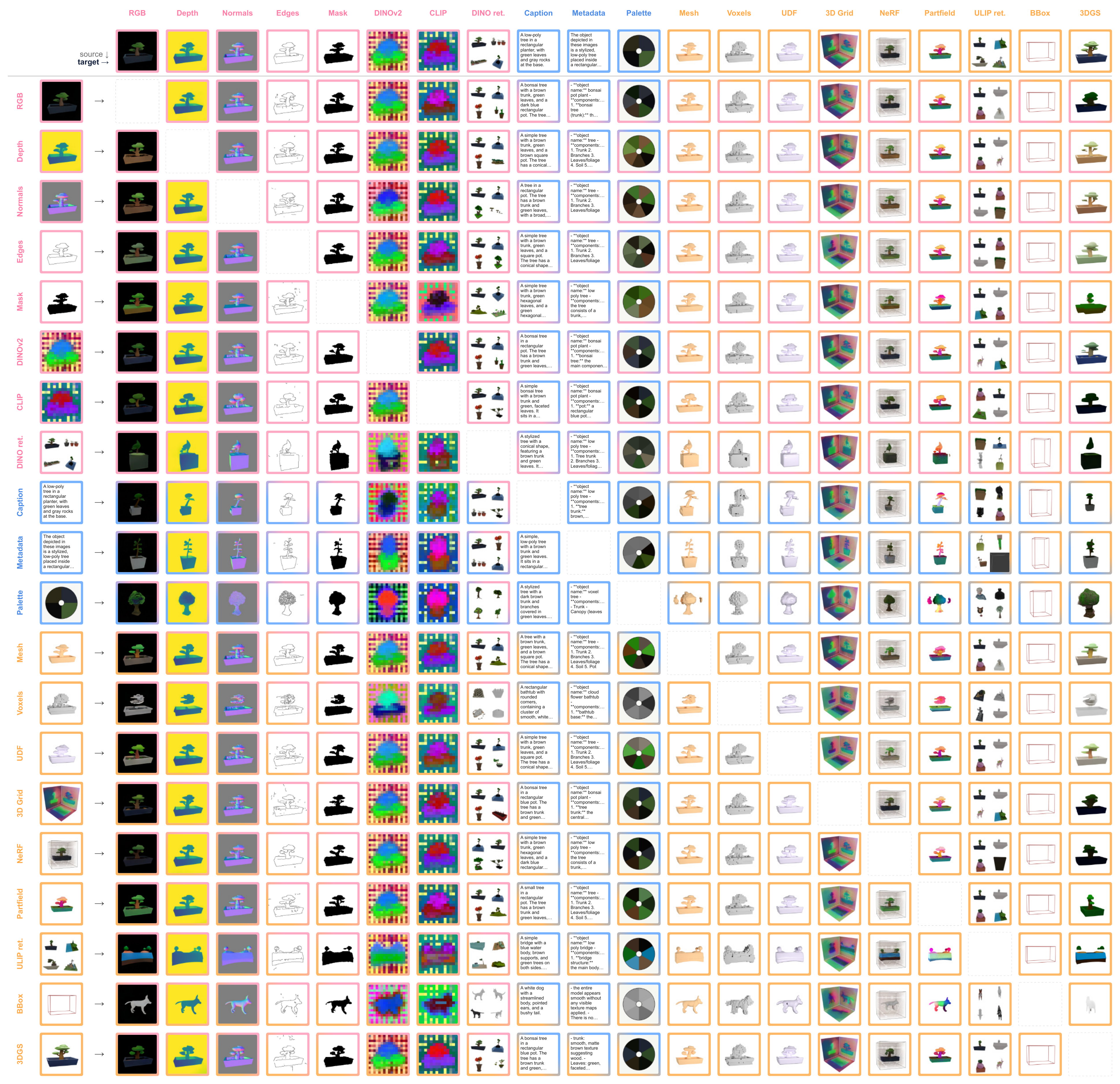}
  \caption{
      \textbf{Additional any-to-any generation.} \modelname generates all modalities from a single RGB input of a potted plant.
  }
  \label{fig:any2any_tree}
\end{figure}

\begin{figure}[t]
  \centering  
  \includegraphics[width=\textwidth]{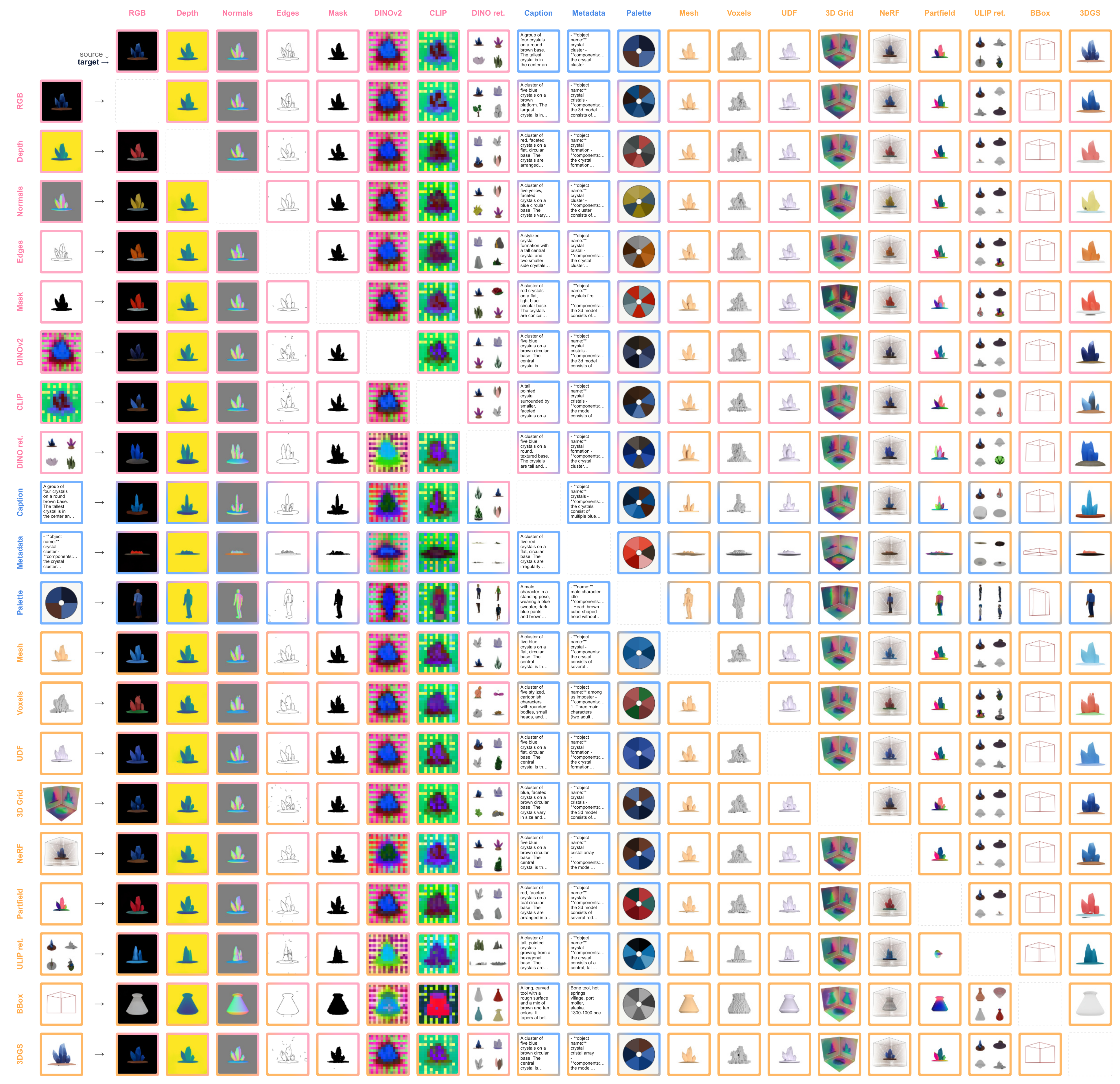}
  \caption{
      \textbf{Additional any-to-any generation.} \modelname generates all modalities from a single RGB input of a crystal.
  }
  \label{fig:any2any_crystal}
\end{figure}

\begin{figure}[t]
  \centering  
  \includegraphics[width=\textwidth]{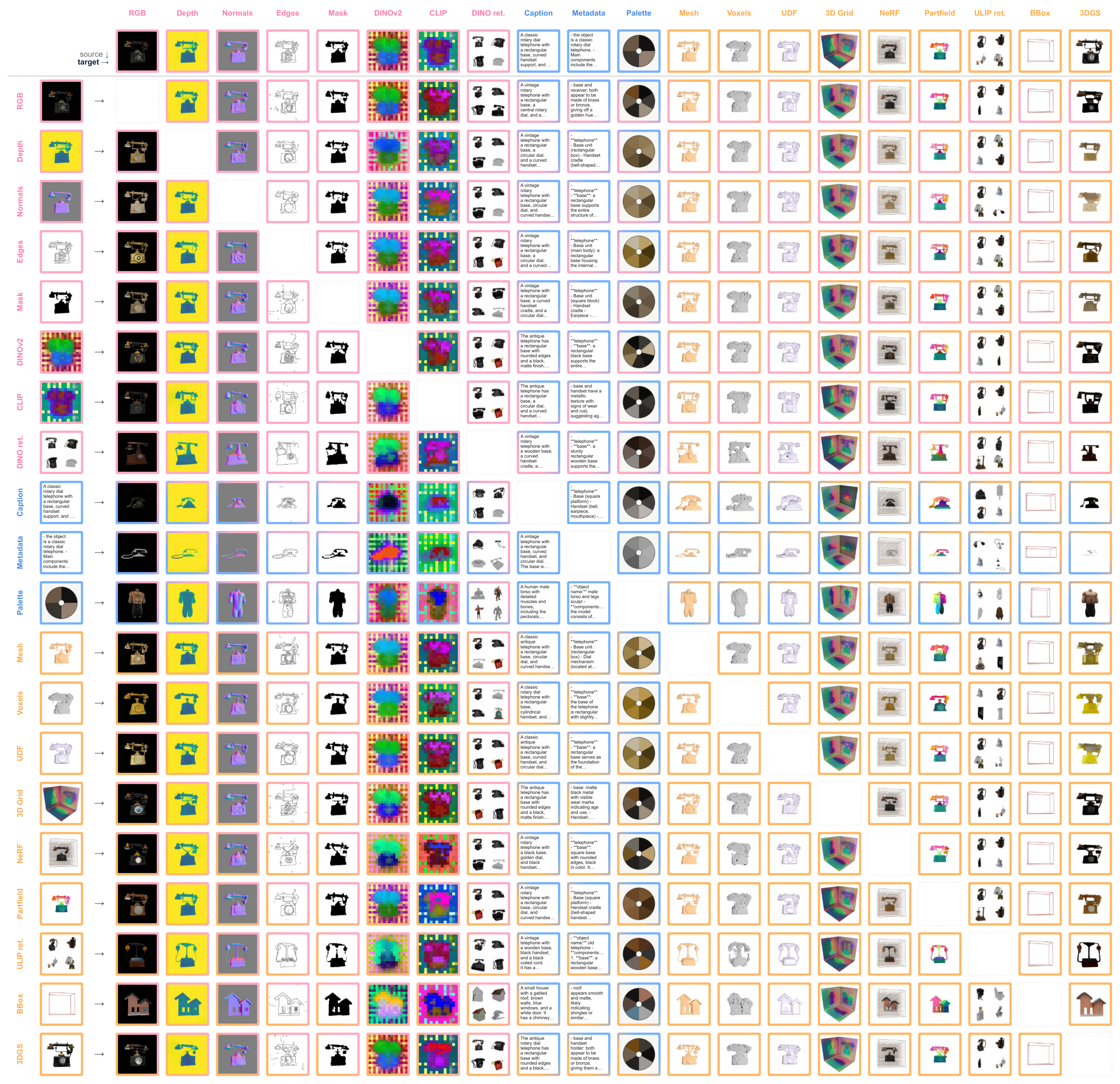}
  \caption{
      \textbf{Additional any-to-any generation.} \modelname generates all modalities from a single RGB input of a telephone.
  }
  \label{fig:any2any_telephone}
\end{figure}

We provide additional qualitative examples of any-to-any generation in \cref{fig:any2any_tree,fig:any2any_crystal,fig:any2any_telephone}.

\subsection{In-the-wild performance}
\label{supp:in-the-wild}

\modelname is trained on objects represented in a canonical Objaverse camera frame. To extend the model to unposed images, we therefore predict the transformation required to map an arbitrary input image into this canonical frame. Given a single RGB image, we first use a flow-matching pose estimator to predict the corresponding Objaverse-aligned camera pose while accounting for azimuthal ambiguities. We additionally predict the scale and image-plane shift required to match the object framing seen during training, and use a separate predictor to compensate for arbitrary camera roll.

\Cref{tab:pose_prediction_eval_main} evaluates these components progressively. On held-out Objaverse-XL, replacing ground-truth poses with predicted poses results in only a small degradation (20.113 to 19.652 PSNR), showing that the downstream model is robust to realistic pose-prediction errors. More importantly, although the pose predictor is trained exclusively on Objaverse, the same behavior transfers to GSO: performance decreases only from 21.945 to 21.642 PSNR when replacing ground-truth with predicted poses. This suggests that the pose predictor generalizes beyond the distribution on which it was trained. Predicting scale/shift and handling arbitrary roll further relax the assumptions on the input, at the cost of progressively larger degradation as errors accumulate across the canonicalization pipeline.

\cref{fig:omnidimm_real_world} also shows the qualitative performance of \modelname on real-world samples from the internet, which demonstrates that although the model is trained only on Objaverse-XL, it can take any RGB image as input and lift it into any of the 9 3D modalities handled by \modelname.

\clearpage

\section{Pseudolabeling Pipeline and Modality Selection}
\label{supp:pseudolabeling_modalities}

\subsection{Dataset Source}
\label{supp:data_source}

We construct an aligned dataset spanning 1D, 2D, and 3D modalities using assets from Objaverse-XL \cite{Deitke2023ObjaverseXLAU}. Objaverse-XL is a large-scale dataset of objects collected from five data sources, consisting primarily of indexed 3D assets from public GitHub repositories, as well as objects from Thingiverse, Sketchfab, Polycam, and the Smithsonian Institution. After deduplication and filtering for compatibility with Blender \cite{blender} rendering, these assets yield 10 million objects. Given the inherent noise in this large-scale crawled dataset, we pretrain \modelname on the Cap3D subset \cite{luo2023scalable}, a curated collection of 1.6 million assets from Objaverse-XL that includes approximately 780k objects from Objaverse v1.0 \cite{Deitke2022ObjaverseAU}, along with objects from Sketchfab and GitHub filtered using quality proxy estimates \cite{Deitke2023ObjaverseXLAU}. Using Cap3D provides two key advantages: it enables pretraining on higher-quality data and provides existing captions generated via the pseudo-labeling procedure of DiffuRank \cite{luo2024view}. We further filter the Cap3D subset to ensure compatibility with the modality derivation pipelines for all considered modalities, resulting in a final dataset of 972k objects.

We use textured object meshes as a `grounding' modality: a canonical representation from which all other modalities are derived. In prior 1D and 2D works such as 4M~\cite{4m,4m21}, images and text serve this role, with additional modalities obtained using expert models (\eg, depth or normal estimators). For explicit 3D data, representations such as voxels, point clouds, and meshes are fundamentally linked through classical geometric transformations. We select meshes because they offer the highest geometric fidelity, providing a rich, continuous surface representation from which other discrete 3D formats can be accurately extracted. Furthermore, meshes are the most abundant textured 3D representation that supports dense, hole-free rendering. This allows us to directly synthesize high-quality 2D modalities, such as multi-view RGB, which can subsequently be used to derive additional modalities. Together, these properties make textured meshes the ideal `grounding' modality for our dataset.

\subsection{Modality List}

The complete set of modalities that we use to train \modelname is:
\begin{table}[ht]
\centering
\setlength{\leftmargini}{1.8em}
\begin{tabularx}{\linewidth}{>{\raggedright\arraybackslash}X >{\raggedright\arraybackslash}X >{\raggedright\arraybackslash}X}
\textbf{1D} \newline \textit{Text-like data} &
\textbf{2D} \newline \textit{Single/multi-view image} &
\textbf{3D} \newline \textit{3D models} \\
\begin{enumerate}
    \item Captions
    \item Metadata
    \item Colour palettes
\end{enumerate}
&
\begin{enumerate}
    \setcounter{enumi}{3}
    \item RGB
    \item Depth
    \item Surface normals
    \item Masks
    \item Canny edges \cite{cannycomputational}
    \item Global DINOv2 features \cite{oquab2023dinov2}
    \item Dense DINOv2 feature maps \cite{oquab2023dinov2}
    \item Dense CLIP feature maps \cite{radford2021clip}
\end{enumerate}
&
\begin{enumerate}
    \setcounter{enumi}{11}
    \item Mesh geometry
    \item Voxels
    \item \glspl*{udf}
    \item \glspl*{3dgs} \cite{kerbl20233dgaussiansplatting}
    \item \gls*{nerf} weights \cite{hu2023nerf}
    \item \gls*{nerf} grids \cite{hu2023nerf}
    \item Part features \cite{liu2025partfield}
    \item 3D bounding boxes
    \item ULIP-2 embeddings \cite{xue2024ulip2}
\end{enumerate}
\end{tabularx}
\end{table}

\subsection{1D Modalities}

\noindent \textbf{Captions:} Joint training with captions enables generation from text, steerable conditioning and captioning for any multi-view 2D modality or 3D modality supported by \modelname. As mentioned in \cref{supp:data_source}, we use captions from Cap3D~\cite{luo2023scalable}, which are generated by first rendering multiple views of an object and captioning them with BLIP-2~\cite{li23blip2}. Next, DiffuRank \cite{luo2024view} evaluates and ranks these view-dependent captions to identify the most informative perspectives. Finally, GPT-4V \cite{gpt4vision} synthesizes the top-ranked views into a global caption for the 3D asset.

We additionally include captions from Marvel-40M~\cite{sinha2025marvel} for objects from Objaverse v1.0 \cite{Deitke2022ObjaverseAU}, as captions for Objaverse-XL objects are were not publicly available when \modelname was trained. To generate these captions for an object, multi-view images and any available human annotations were used to generate a detailed visual description of the object with InternVL2~\cite{chen2023internvl,chen2024far}, which is compressed into 5 hierarchical levels of caption complexity with Qwen2~\cite{yang2024qwen2}. We include all 5 captions wherever possible in addition to the Cap3D caption of an object to enable complex and broad text support by \modelname. When caption tokens are used during model training a caption complexity was randomly sampled and treated as the caption for the object.

\noindent \textbf{Metadata:} The detailed visual description provided by Marvel-40M~\cite{sinha2025marvel} consists of a range of self-contained data about different aspects of the object, namely \textit{Name and Components}, \textit{Shape and Geometry}, \textit{Texture and Materials}, \textit{Colours} and \textit{Contextual Environment}. In addition Marvel-40M also provides the original human-labeled metadata in the form of \textit{Human Name}, \textit{Human Tags} and \textit{Human Description}. These all provide meaningful metadata as text that can be used to describe and hence control a contained aspect of an object when generating with \modelname. As such, we include all of these textual metadata sources when available. Similar to captions, we sample a random metadata type at train time when metadata tokens are required.

\noindent \textbf{Colour palettes:} For a given object we extract multiple levels of colour palettes from the multi-view RGB renders of said object used as the RGB modality. The non-background pixels of all 20 views are collected and K-Means++~\cite{arthur2007kmeans} clustering with $k=1,2,...,7$ is used to extract 7 colour palette complexities. These palettes can be used to texture objects without direct colour-pixel aligment with different degrees of constraints employed dependent on the level of palette specificity used. Similar to the other 1D modalities, we sample a random palette complexity at train time when palette tokens are required.

\subsection{2D Modalities}

\noindent \textbf{RGB, Depth, Normals \& Masks:} We include RGB for standard multi-view 2D compatibility and masks to enable foreground-background separation. We also incorporate depth and surface normals as standard 2.5D modalities that bridge 2D and 3D representations. We render these four modalities directly from object meshes in Blender using the \textit{EEVEE} render engine. We center and normalize the input meshes to fit within a unit sphere and set up uniform lighting with a cube of area lights surrounding the object. For each object, we render 20 distinct views from a bounding sphere of radius 2. To ensure broad spatial coverage, camera positions are selected using \gls{fps}: each subsequent view is chosen from 30 random candidates to maximize the geometric distance from all previously selected views. Each camera is placed at the sampled position and oriented toward the origin. We render all images at a resolution of 512$^2$ with a field of view of 60$\degree$. Because \modelname processes multiple views across numerous modalities, the sequence length scales linearly with the number of inputs and quadratically with spatial resolution, easily exceeding tens of thousands of tokens per forward pass. To control this combinatorial growth and maintain a tractable joint token sequence during pretraining, we downsample these renders to 224$^2$ before tokenization. In total, we generate 19.4 million renders per modality for pretraining.

\noindent \textbf{Raw RGB:} While raw RGB captures the same underlying visual information as its tokenized counterpart, it bypasses the reconstruction bottleneck of discrete tokenizers, facilitates continuous end-to-end fine-tuning, and has been shown to improve transfer results \cite{4m,4m21}. To bridge the domain gap with real-world scenes, we augment the rendered RGB images by alpha-blending them with random backgrounds from the Describable Textures Dataset~\cite{cimpoi14describing}. To simulate realistic multi-view environment correlations, we apply the same background texture across all views of a given object with a 50\% probability; otherwise, backgrounds are sampled independently per view. In all cases, we apply random resized cropping with scale factors ranging from 0.5 to 1.0.

\noindent \textbf{Canny Edges:} We incorporate Canny edges \cite{cannycomputational} to enable generation from low-detail inputs such as shapes and sketches. We compute them from the RGB renders using OpenCV \cite{opencv_library}, with low and high hysteresis thresholds of 100 and 200, respectively.

\noindent \textbf{2D Feature Modalities:} We include global DINOv2 embeddings \cite{oquab2023dinov2} as a modality to support diverse downstream applications, such as multimodal retrieval. We also incorporate dense DINOv2 \cite{oquab2023dinov2} and CLIP \cite{radford2021clip} feature maps, which can serve as chaining modalities to improve generation quality. We extract DINOv2 features using the \texttt{DINOv2-B14} model, deriving the global feature from the \texttt{[CLS]} token and the dense feature maps from the corresponding image patch tokens. We extract a distinct global feature for each rendered view rather than computing a single aggregated object-level embedding. Because 2D projections of a 3D object vary substantially with camera pose, the corresponding embeddings are highly view-dependent. We verified this empirically through cross-retrieval tests on multi-view samples: although adjacent camera angles generally yield similar embeddings, disparate views often exhibit little apparent similarity. Consequently, naively averaging these view-specific features would produce a collapsed, uninformative representation. For CLIP feature maps, we use the pretrained \texttt{CLIP-B16} model, extracting image features obtained from the final transformer layer and applying the final layer normalization.

\subsection{3D Modalities}

\noindent \textbf{3D Bounding Boxes:} The 3D bounding box of an object controls its approximate shape and so can be used to bound one or more axis of an object's geometry to a fixed length, enabling more specificity when generating from text while keeping the details of the object geometry unconstrained. We extract 3D bounding boxes directly from Blender after an object mesh has been normalized.

\noindent \textbf{Voxels \& \glspl{udf}:} Voxels indicate the occupancy status of locations in 3D space and provide a coarse representation of an object's geometry, which can be used to generate detailed 3D models from weak conditioning. \Glspl{udf} encode the minimum distance from a point to the object's mesh surface, providing a detailed, dense description of geometry that can be readily extracted from various 3D representations such as meshes and point clouds. We generate these modalities from object meshes using Open3D \cite{Zhou2018}. We determine filled voxels by identifying all voxels that intersect a mesh triangle at a resolution of 32$^3$. We compute \glspl{udf} by ray casting on a dense 3D grid with a resolution of 64$^3$.

\noindent \textbf{\glspl{3dgs}:} \glspl{3dgs} are a modern, high-fidelity textured 3D representation that enables high-quality image rendering via rasterization and conversion to meshes through algorithms such as marching cubes \cite{marchingcubes}. To include \glspl{3dgs} as a modality, we use Trellis \glspl{slat}~\cite{xiang2025structured}, which decode to Gaussian splats. These \glspl{slat} form a sparse representation of the object and are obtained by training a VAE to predict Gaussian splats from multi-view inputs.

To obtain the \glspl{slat} for each object, we follow the procedure of Xiang \etal~\cite{xiang2025structured}. We capture 100 uniformly sampled images for each object and extract DINOv2 feature maps from them. We derive a surface voxel structure at a resolution of $64^3$ from the mesh and then project the multi-view average of the DINOv2 feature maps onto the surface voxels. Finally, we encode the augmented voxels with a sparse VAE to obtain the final \glspl{slat}, which we use as the representation for \glspl{3dgs}.

\noindent \textbf{\gls{nerf} Weights:} \glspl{nerf} are another recent, high-quality 3D representation commonly used besides \glspl{3dgs}. They enable rendering novel views of an object by predicting a 3D RGB and density field defined in all points in space that used in the rendering equation. However, \glspl{nerf} are typically trained separately for each object, making their derivation challenging and unscalable at the scale of our pretraining dataset. In addition, it is unclear how learnable the resulting space of independently trained \glspl{nerf} would be. Instead, we re-implement the generalizable \gls{nerf} model Instant3D~\cite{instant3d2023}, which predicts a set of triplane features for each object that a shared MLP decodes into RGB values and densities at any point in space. We therefore treat these triplanes as equivalent to the weights of a \gls{nerf} for a given object and use them as our \gls{nerf} weight modality. Each triplane consists of three planes with a resolution of 64$^2$.

\noindent \textbf{\gls{nerf} Grids:} Prior work has shown that discretizing the color and density fields predicted by \glspl{nerf} yields an effective 3D modality \cite{hu2023nerf,irshad2024nerfmae}. This provides an explicit spatial description of textured appearance, making it a useful representation. To obtain these grids, we use the aforementioned triplanes and decode them with the shared MLP. Then, for each point in a grid with resolution $64^3$, we query the corresponding RGB and density values. Note that, while \gls{nerf} weights can be interpreted as the 3D analogue of feature maps, \gls{nerf} grids are closer to voxels. Despite some redundancy in how these modalities are obtained, the way information is structured in the two representations differs, and so do the resulting tokens.

\noindent \textbf{Part Features:} Parts in 3D are often ill-defined and task-specific, with meaningful decompositions existing at different levels of specificity depending on the context. Therefore, instead of learning a fixed level of part segmentation granularity, we learn a part feature field that can be decoded at different levels of part complexity. We use PartField~\cite{liu2025partfield} to derive these part features. We sample 100,000 points per object, which the PartField model transforms into part triplanes with a resolution of 128$^2$. We use this triplane as our part feature modality.

This triplane can be sampled at any point in 3D space to obtain the corresponding part feature, similar to a \glspl{nerf} triplane. We visualize part features for a model by querying points on the surface of the ground-truth mesh to form a point cloud and, for each point, querying the triplane for the corresponding part feature. We then reduce the dimensionality of these features to 3 using PCA to obtain a color for each point. To extract parts from the part features, we cluster them using a method such as $k$-means, thereby partitioning an object into $k$ parts. This enables us to control the complexity and granularity of the extracted parts through the clustering method and the choice of level.

\noindent \textbf{ULIP-2 Embeddings:} We include a global representation of each object by using its ULIP-2 \cite{xue2024ulip2} embedding as a modality. ULIP-2 aligns features for a 3D object, extracted with a Point-BERT \cite{yu2021pointbert} model, with pretrained CLIP \cite{radford2021clip} image-text features. As such, the ULIP-2 embedding is aligned with the underlying object's 2D renders and text caption, providing a global semantic feature. ULIP-2 embeddings can be used for purposes similar to those of CLIP embeddings, namely matching 3D models to images and text through feature similarity or performing 3D retrieval.

To extract ULIP-2 embeddings, we randomly sample 8,192 colored points from the surface of each object and process them with ULIP-2's Point-BERT \cite{yu2021pointbert} encoder, which is aligned with OpenCLIP (\texttt{ViT-G/14}) \cite{cherti2023reproducible}.

\section{Tokenizer Training Details}
\label{supp:tokenizer_training}

\begin{figure}[t]
  \centering  
  \includegraphics[width=0.9\textwidth]{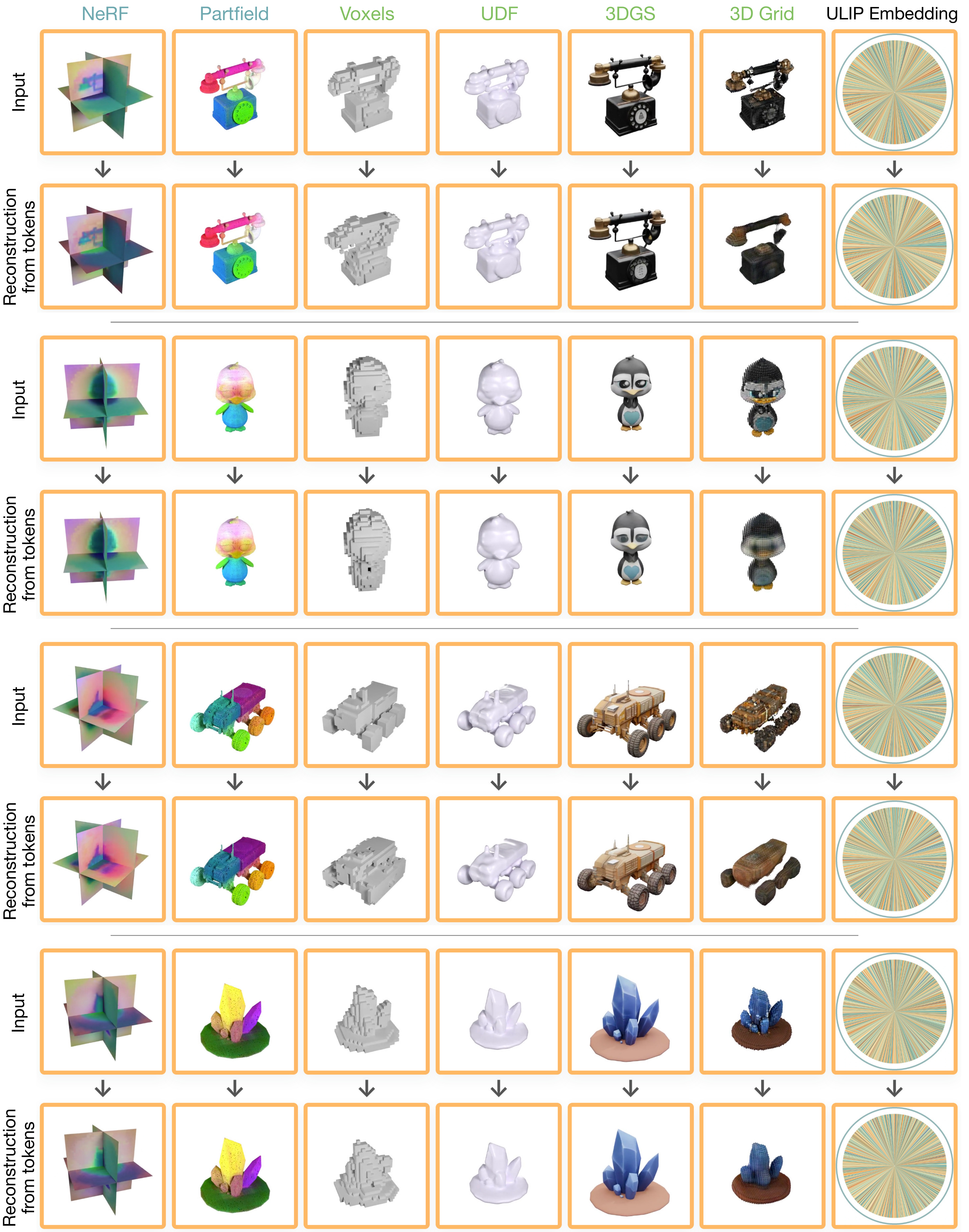}
  \caption{\textbf{Qualitative results of our novel tokenizers.} We train a set of tokenizers for 3D modalities that have not previously been tokenized. Our tokenizers reconstruct full 3D models from a small number of discrete tokens, successfully recovering geometry, texture, and semantics.}
  \label{fig:tokenizer_quals}
  \vspace{-2em}
\end{figure}

\subsection{1D Tokenization \& 3D Bounding Box Tokenization}

We tokenize captions, metadata, colour palettes and 3D bounding boxes with the Llama-2 tokenizer~\cite{touvron2023llama}.

\noindent \textbf{Caption and Metadata:} We insert an additional token of the form \texttt{v0=x}, where \texttt{x} is an integer, to the beginning of each caption and metadata type to signify respectively what level of complexity and metadata type the current text should be. This enables the caption or metadata type to be specified when these modalities are generated.

\noindent \textbf{Colour Palette:} Palettes are represented as a set of four tokens corresponding to palette complexity and R, G, B colour values. As the extracted palettes are 8-bit colours, no information is lost from tokenization.

\noindent \textbf{3D Bounding Box:} Each axis of the 3D bounding box of a normalized object can take any value over the range $[-1,1]$. Each of the 6 bounding box values (x, y, z, -x, -y, -z) are quantized to 1000 bins over the full potential range and hence represented as a sequence of tokens. For example, a bounding box $(-0.7677, -0.5597, -0.3119),(0.7677, 0.5597, 0.3119)$ would be mapped to \texttt{[v0=116 v1=220 v2=344 v3=883 v4=779 v5=655]}. While there is some information loss due to quantization, this is at most 0.002 units of error, a negligible amount for almost any use of the 3D bounding box modality.

\subsection{2D Tokenization}
\label{supp:1d2dtokenization}

\begin{figure}[ht]
    \centering
    \begin{subfigure}[t]{.24\linewidth}
        \includegraphics[width=\linewidth]{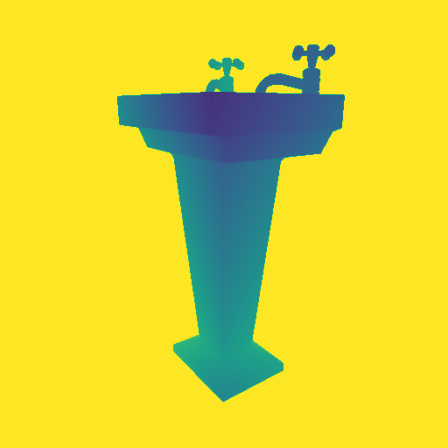}
        \caption{Ground truth}
    \end{subfigure}
    \begin{subfigure}[t]{.24\linewidth}
        \includegraphics[width=\linewidth]{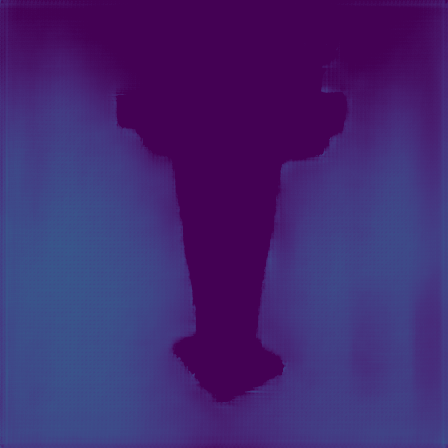}
        \caption{4M \cite{4m}}
    \end{subfigure}
    \begin{subfigure}[t]{.24\linewidth}
        \includegraphics[width=\linewidth]{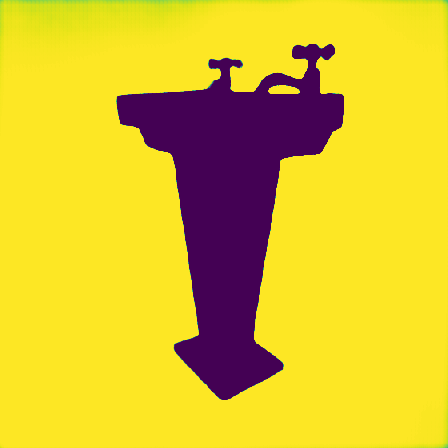}
        \caption{FT 4M \cite{4m}}
        \label{fig:depth_ft_4m}
    \end{subfigure}
    \begin{subfigure}[t]{.24\linewidth}
        \includegraphics[width=\linewidth]{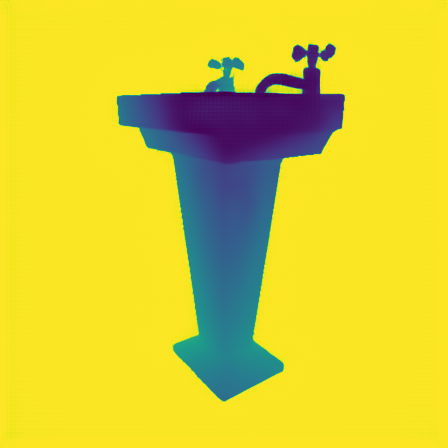}
        \caption{FT 4M \cite{4m} fg/bg}
        \label{fig:depth_ft_4m_weight}
    \end{subfigure}
    
    \begin{subfigure}[t]{.24\linewidth}
        \includegraphics[width=\linewidth]{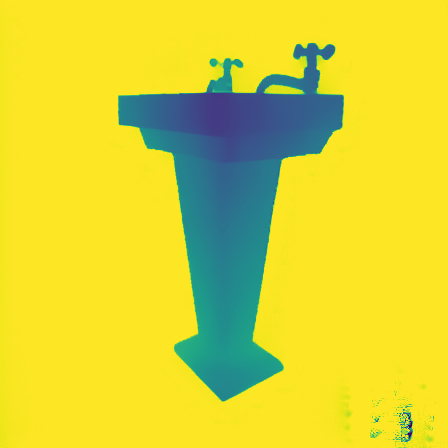}
        \caption{COSMOS \cite{agarwal2025cosmos}}
        \label{fig:depth_cosmos}
    \end{subfigure}
    \begin{subfigure}[t]{.24\linewidth}
        \includegraphics[width=\linewidth]{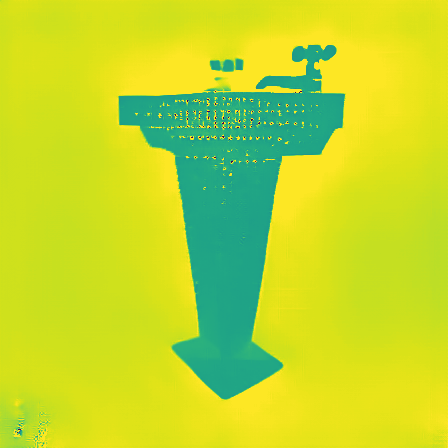}
        \caption{COSMOS \cite{agarwal2025cosmos} log-disparity}
    \end{subfigure}
    \begin{subfigure}[t]{.24\linewidth}
        \includegraphics[width=\linewidth]{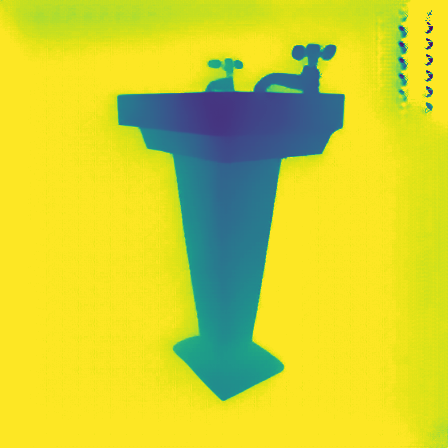}
        \caption{COSMOS \cite{agarwal2025cosmos} log-log-disparity scaled}
        \label{fig:depth_loglogdyn}
    \end{subfigure}
    \begin{subfigure}[t]{.24\linewidth}
        \includegraphics[width=\linewidth]{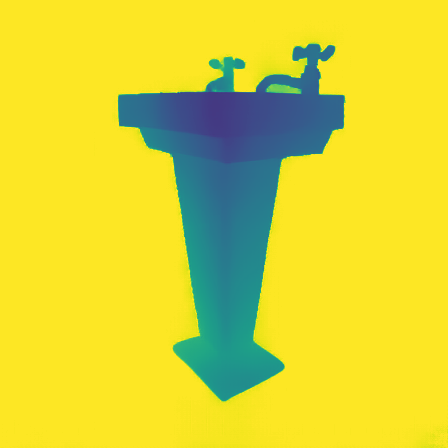}
        \caption{COSMOS \cite{agarwal2025cosmos} log-log-disparity (ours)}
        \label{fig:depth_loglog}
    \end{subfigure}
    
    \caption{\textbf{Depth tokenizer. }Qualitative comparison of different depth tokenization approaches.}
    \label{fig:depth_comparison}
\end{figure}

To tokenize multi-view 2D modalities, we apply pretrained 2D tokenizers to each view separately. View locations are then disambiguated within the model using positional embeddings rather than being handled by the tokenizers.

\noindent \textbf{RGB and Depth:} We use the COSMOS discrete image tokenizer \cite{agarwal2025cosmos} with a patch size of 16. To match how COSMOS handles transparent images, we replace the background of the RGB object renders with a solid black background via alpha blending before tokenization. We clip the rendered metric depth to $z_{raw}\in[1,3]$, which corresponds to the maximal depth range in our rendering setup given the unit-sphere mesh normalization and fixed camera distance. We then normalize these clipped values to $z_{norm}\in[\epsilon,1]$, with $\epsilon = 10^{-6}$. Given the inherent domain gap between relative depth estimated from real-world images and our rendered metric depth, the pretrained 4M \cite{4m} depth encoder is unsuitable out of the box. We evaluated two fine-tuning strategies for the 4M encoder. First, we applied standard depth processing with a SmoothL1 reconstruction loss (\cref{fig:depth_ft_4m}), which yielded overly smooth foregrounds lacking high-frequency detail. This over-smoothing occurs because our rendered depth values are heavily concentrated at the maximum value, corresponding to the background. To mitigate this imbalance and encourage higher-fidelity foreground representations, we upweighted the foreground prediction penalty by a factor of 10 relative to the background (\cref{fig:depth_ft_4m_weight}) and used a truncated version of the SmoothL1 loss to account for the clipping of predicted values. Despite this, predictions on novel instances remained biased toward lower values, as evident at the nearest point of the faucet. Alternatively, we tested the COSMOS tokenizer \cite{agarwal2025cosmos} directly on normalized depth values to mimic the dynamic range of natural images (\cref{fig:depth_cosmos}); however, this resulted in persistent reconstruction artifacts across samples.

Following common practice in depth estimation \cite{depthanything,hu2024-DepthCrafter}, we instead invert the normalized depth values to obtain disparity $\left( z_{norm}\in[\epsilon,1] \rightarrow d\in\left[1,\frac{1}{\epsilon}\right] \right)$. Using disparity instead of normalized metric depth expands the numerical resolution of the foreground and compresses the empty background. Finally, we apply a log-log transform to the disparity, $d_{log} = \log(\log(d+1))$. This double logarithm aggressively squashes the extreme long-tail disparity distribution, which ranges from 1 to $10^6$ given our choice of $\epsilon$, into a dynamic range that is highly compatible with the natural-image priors of the tokenizer. Empirically, these transformations enable high-fidelity depth tokenization using the unmodified COSMOS tokenizer \cite{agarwal2025cosmos} (see \cref{fig:depth_loglog}). We also tested scaling the log-log distribution (\cref{fig:depth_loglogdyn}) to strictly match the COSMOS RGB dynamic range, but this reintroduced artifacts, confirming that our unscaled log-log disparity is the optimal processing pipeline. Ultimately, this pipeline yields 196 tokens per view for both RGB and depth modalities.

\noindent \textbf{Normals \& Masks:} We finetune the tokenizers from 4M-21 \cite{4m21} using their original training objectives to account for the domain gap between the pseudo-labeled modalities obtained with expert models from real-world images and our rendered values. The normal map tokenizer is a diffusion-based VAE \cite{shi2022divae}, and the mask tokenizer is a ViT-based \cite{dosovitskiy2020image} VQ-VAE \cite{van2017neural}. For normals, we transform the global normal values obtained from Blender \cite{blender} into view-space normal vectors, ensuring that they remain invariant to the object's global orientation. We normalize the resulting view-specific normals to unit length and linearly map their components from $[-1,1]$ to $[0,1]$ to use the standard RGB processing pipeline. For masks, we likewise adopt the standard image processing pipeline and binarize the resulting image to serve as the ground-truth target for the binary cross-entropy loss. Since the masks in 4M-21 \cite{4m21} were originally designed for SAM instances, they operate at a spatial resolution of $64^2$, which is insufficient to represent fine object details. We address this limitation by increasing the resolution to $224^2$ and bilinearly interpolating the positional embeddings of the patches, leveraging the flexibility of the underlying ViT architecture.

\noindent \textbf{Edges \& Features:} We tokenize the edge and feature modalities using the pretrained tokenizers from 4M-21~\cite{4m21}. The edge tokenizer is a VQ-VAE with a diffusion decoder \cite{shi2022divae} that produces 196 tokens per view. The global DINOv2 tokenizer is a bottleneck-MLP discrete VAE with Memcodes quantization \cite{mama2021nwt}, yielding 16 tokens per view. Dense DINOv2 and CLIP features are tokenized into 256 and 196 tokens, respectively, using ViT-based VQ-VAEs \cite{van2017neural}.

\subsection{3D as Dense 2D}

We tokenize triplane-based modalities with 2D VQ-VAEs, processing the three planes separately. We find that this independent processing improves reconstruction quality by exploiting the orthogonal decomposition of the 3D field, inherently promoting equivariance to spatial axis permutations. In practice, we concatenate the three planes along the batch dimension for independent processing. Each modality uses different tokenizer components to improve performance.

\noindent \textbf{\gls{nerf} Weights:} We tokenize \gls{nerf} weight triplanes with a VQ-VAE that uses a ViT-B encoder and decoder with a vocabulary size of 8,192. We encode each plane with a patch size of 2, compressing each plane into 1,024 tokens, for a total of 3,072 tokens per triplane. In addition to the standard L2 reconstruction loss, we apply an LPIPS loss to renders from the predicted triplanes. The LPIPS loss is weighted $2\times$ more strongly than the other losses.

\noindent \textbf{Part Features:} We tokenize part feature triplanes with a VQ-VAE that uses a ViT-B encoder with a patch size of 8 and a vocabulary size of 8,192. Each plane is therefore compressed into 256 tokens, for a total of 768 tokens per triplane. We use a Patched Diffusion Model decoder with a patch size of 2 to obtain sharp results.

\subsection{3D as Dense 3D}

\subsubsection{Voxels, \glspl{udf} \& \gls{nerf} Grids:}

\begin{table}[t]
\centering
\caption{Voxel tokenizer performance with different training loss functions. We find that L2 loss with no sigmoid applied before loss computation has the best performance but overall performance is very similar across losses.}
\label{tab:vox}
    \begin{tabular}{lcc}
    \toprule
     Loss function &  Accuracy (\%) $\uparrow$ & F1 score $\uparrow$  \\ 
     \midrule
     Binary Cross Entropy & 99.06 & 0.872 \\
     L2 & 99.07 & 0.875 \\
     L2 (no sigmoid) & \best{99.12} & \best{0.880} \\
     \bottomrule
    \end{tabular}
\end{table}

We tokenize modalities represented as dense 3D grids with 3D VQ-VAEs that use 3D-CNN encoders and decoders, downsampling the modalities by a factor of 8 and using a vocabulary of 8,192.

For voxels, we found that training with L2 reconstruction and thresholding the final output marginally improves performance over binary cross-entropy loss (\cref{tab:vox}). Each voxel grid is compressed into 64 tokens.

For \gls{udf} and \gls{nerf} grids, we likewise use L2 reconstruction, as it produces high-quality reconstructions without other modifications. Each of these grids is compressed into 512 tokens.

\subsubsection{Trellis Latents (\gls{3dgs})}
The Trellis-\glspl{slat} are a sparse representation in a $64^3$ voxel space, in which only active (surface) voxels carry information. To tokenize these \glspl{slat}, we convert the sparse structure into a dense grid, setting inactive voxel representations to zero. We train a 3D-CNN-based VQ-VAE~\cite{van2017neural} that downsamples the representation to $16^3$ voxels with a discrete quantization bottleneck, yielding 4,096 tokens per object. The 3D-CNN decoder has two heads: one predicts an occupancy map, \ie, the active-voxel structure, and the other predicts the latents, which are gated by the active-voxel prediction to produce the final \glspl{slat}. In addition to reconstruction losses on the structured latent, we apply rendering losses by decoding the predicted latent into Gaussian splats.
Note that we densify the \glspl{slat} for convenience so that they can be used within our generic dense 3D tokenization pipeline. Although this process introduces irrelevant values in inactive voxels, the tokenizer's bottlenecks and latent quantization compress the resulting representation effectively.

\begin{table}[t]
\centering
\caption{\textbf{Trellis tokenizer ablations.} We find that using an occupancy (occ.) loss significantly improves the results, while increasing the number of tokens per object from 512 ($8^3$) to 4,096 ($16^3$) further improves reconstruction quality. The reconstruction loss is binary cross-entropy (BCE), while the rendering loss combines MSE, LPIPS, and SSIM.}
\label{tab:trellis_tok}
    \begin{tabular}{lcc}
    \toprule
     Method & Reconstruction Loss $\downarrow$ & Rendering loss $\downarrow$ \\ 
     \midrule
     512 tokens & 0.037 & 0.149 \\
     512 tokens + Occ. Loss & 0.024 & 0.051 \\
     4096 tokens + Occ. Loss & \best{0.009} & \best{0.035} \\
     \bottomrule
    \end{tabular}
\end{table}

As shown in \cref{tab:trellis_tok}, we found that downsampling to an $8^3$ representation (using 512 tokens per object) yields a high loss and leads to inconsistent, poor reconstructions, especially for cases with fine shape or texture details. Furthermore, the separate occupancy prediction and reconstruction losses provide significant performance improvements.

\subsection{Other 3D Modalities}

\noindent \textbf{Mesh Geometry:} To tokenize mesh geometry, we use the pretrained Cube tokenizer. The Cube tokenizer takes 8,192 points and surface normals, which we sample from the surface of the Objaverse-XL meshes. Each mesh is compressed into 512 tokens with a codebook size of 16,384.

\noindent \textbf{ULIP-2 Embeddings:} We train a discrete VAE with Memcodes quantization \cite{mama2021nwt}, a codebook of size 256, \ie, 256 distinct tokens, and a bottleneck-MLP \cite{bachmann2023scaling} encoder and decoder. This codebook size optimizes reconstruction performance while minimizing the number of tokens needed to represent the embedding (\cref{tab:ulip}). We train the tokenizer for 30 epochs using a cosine-similarity loss.

\begin{table}[t]
\centering
\caption{ULIP-2 tokenizer performance for various codebook sizes}
\label{tab:ulip}
\resizebox{\linewidth}{!}{
    \begin{tabular}{lccccccccc}
    \toprule
     \# Codebooks & & &  Cosine Similarity $\uparrow$ & & & BLEU (ModelNet40) $\uparrow$  & & & BLEU (Lvis) $\uparrow$  \\ 
     \midrule
     8 & & &  0.93  & & & 0.80  & & & 0.71 \\
     32 & & &  0.95  & & & 0.85  & & & 0.78 \\
     128 & & &  0.97  & & & 0.89  & & & 0.84 \\
     256 & & &  \best{0.98}  & & & \best{0.91}  & & & \best{0.87} \\
     512 & & &  \best{0.98}  & & & \best{0.98}  & & & 0.86 \\
     1024 & & &  0.97  & & & 0.87  & & & 0.81 \\
     \bottomrule
    \end{tabular}
    }
\end{table}

\section{Model Architecture}
\label{supp:model}

\modelname is a modified Transformer encoder-decoder model \cite{vaswani2017attention}, with changes designed to improve performance and ease of training. Full model settings are listed in \cref{tab:model}.

\subsection{Model Structure}

Prior work shows that increasing transformer depth is a more efficient way to achieve performance gains at this scale~\cite{tay2021scale,huang2023masked,alabdulmohsin2023getting}. Therefore, we make both the transformer encoder and decoder deeper than in standard transformer models by following a \textit{DeepNarrow} strategy~\cite{tay2021scale}, using 36 blocks in each. We use a transformer block with $dim = 1024$ and 16 attention heads, keeping the dimension per head fixed at 64, while setting the MLP size to the standard ratio of $4 \times dim$~\cite{devlin-etal-2019-bert,raffel2020exploring}. Overall, this makes \modelname a 1 billion parameter model. Such deep, narrow models can be unstable during training, so we apply \gls{lns} to improve stability~\cite{sun2025curse}. In a small-scale proxy sweep, we empirically find that applying \gls{lns} both after LayerNorm \cite{ba2016layer} and after the attention and MLP layers yields the best results. We use SwiGLU activations \cite{shazeer2020swiglu} and no biases, which has been shown to improve performance~\cite{4m21}. We also use query-key normalization~\cite{henry2020query} to ensure stable training across modalities with widely varying token counts. Finally, we apply $\mu$P~\cite{yang2021tuning} parameter scalings to enable effective hyperparameter transfer from small-scale proxies.

\subsection{Positional \& Modality Embeddings}

To enable \modelname to distinguish tokens from different modalities, we add learnable modality embeddings to the embedded tokens. The modality embeddings have the same dimensionality as the embedded tokens and are shared within each modality. Positional embeddings are applied according to the modality type (\cref{fig:model}).

\noindent \textbf{1D \& 3D Bounding Box Positional Embeddings:} We add fixed 1D sine-cosine embeddings to the token embeddings of captions, metadata, colour palettes and 3D bounding boxes.

\noindent \textbf{Multi-view 2D Positional Embeddings:} We extract Pl{\"u}cker rays \cite{plucker1828analytisch} from the ground-truth camera poses of the renders to describe the source camera location of each view for 2D modalities. Each ray is a 6D vector that describes the direction and moment of the frustum cast from the camera that generated the image patch centered at a given token. Thus, the Pl{\"u}cker rays connect image patches to the corresponding 3D locations from which they were generated, bridging 2D and 3D. We further augment these rays with 2D screen \glspl{ndc} to provide image-space location information, similar to RayDiffusion \cite{zhang2024raydiffusion}. The resulting 8D position vector is encoded with a small feedforward encoder comprising two linear layers separated by a GeLU activation \cite{hendrycks2016gaussian}, with a hidden dimension of 128.

Global multi-view features instead use only the directional component of the Pl{\"u}cker rays to distinguish different views, because the moments average to zero and the tokens are not patch-aligned, but instead represent feature components that are not aligned with 3D space. We therefore add an additional 1D sine-cosine embedding for tokens within a single view.

\noindent \textbf{3D Positional Embeddings:} For 3D modalities represented as dense 3D grids, we use 3D sine-cosine positional embeddings to encode token positions. For modalities represented as triplanes, the position within each plane is encoded with 2D sine-cosine positional embeddings. The three planes are distinguished by adding a plane token that is unique to the $XY$, $XZ$, and $YZ$ planes.

\noindent \textbf{ULIP-2 Positional Embeddings:} Because ULIP-2 embeddings \cite{xue2024ulip2} are global features, we use learnable positional embeddings to encode positional information, following the same reasoning as in 4M-21 \cite{4m21}.

\section{Data Sampling}
\label{supp:data_sampling}

Similar to 4M \cite{4m}, the distribution of tokens observed during masked modeling is controlled by Dirichlet distributions with parameters $\alpha_m$ for each modality $m$. Varying $\alpha_m$ controls the sharpness of the distribution and the probability that tokens are sampled from a given modality. If all $\alpha_m < 1$, the sampling is sharper, and entire modalities are more frequently preserved within a sample. Conversely, if all $\alpha_m > 1$, the sampling is smoother, and multiple modalities contribute to each sample more often. A higher $\alpha_m$ value relative to those of other modalities increases the likelihood that the corresponding modality will be sampled; that is, if $\alpha_{m_1} < \alpha_{m_2}$, then $m_2$ will be sampled more frequently than $m_1$. When multiple $\alpha$ mixes are used, their frequencies determine the probability that a given mix is selected for a sample.

\subsection{\texorpdfstring{Pretraining $\alpha$ Mixes}{Pretraining alpha Mixes}}

In contrast to 4M-21~\cite{4m21}, we implement multiple task-specific sampling mixes to ensure that the model encounters important tasks frequently during pretraining. This is necessary because the number of tokens per modality varies substantially, meaning that some important tasks, such as \gls{nvs} or single-view 3D generation, would otherwise appear very infrequently during training under a fully random sampling approach. The $\alpha$ mixes we use are:

\begin{itemize}
    \item \textbf{Any-to-any:} The four masking strategies introduced in 4M-21~\cite{4m21}, with both input and output $\alpha_m$ symmetrically set to 0.01, 0.1, 1.0, and 10.0, respectively, for all $m$. Each mix is seen with frequency 10.
    \item \textbf{RGB-to-RGB:} Predict RGB image tokens from either raw RGB patches or other RGB image tokens, thereby training \gls{nvs} from RGB. These two mixes are each seen with frequency 5.
    \item \textbf{RGB-to-others:} Predict other modalities from either raw or tokenized RGB, both with input $\alpha = 0.01$ to induce a `sharp' sampling distribution. There are three different target mixes: 2D outputs only (multimodal \gls{nvs} from RGB, frequency 5), 3D outputs only (3D generation, frequency 5), or all modalities as outputs (frequency 10). The target $\alpha_m$ values are set to 0.5 for all 2D modalities, all 3D modalities, and all modalities, respectively.
    \item \textbf{2D-to-others:} Two mixes predict from 2D inputs only. All 2D modalities have input $\alpha$ set to 0.5, and the target $\alpha$ values are set to 0.5 for all 2D modalities (complete multimodal \gls{nvs}, frequency 10) and all 3D modalities (multimodal 3D generation, frequency 5).
    \item \textbf{3D-to-others:} Three mixes predict from 3D inputs only. All 3D modalities have input $\alpha$ set to 0.5, and the target $\alpha$ values are set to 0.5 for all 3D modalities (multimodal 3D modeling, frequency 5), all 2D modalities (multimodal rendering, frequency 10), and RGB only (rendering, frequency 5).
    \item \textbf{Text generation:} Text tokens are used as the only input, and all other modalities have target $\alpha$ set to either 0.05 or 0.5, corresponding to `sharp' and `smooth' target distributions. Both mixes have frequency 2.5.
\end{itemize}

\section{Training Method}
\label{supp:training}

\subsection{Pretraining}

\noindent \textbf{Objective:} We train \modelname with a multimodal masked modeling objective. This involves conditioning the Transformer \cite{vaswani2017attention} encoder on a small subset of input tokens from all modalities and predicting a different, non-overlapping subset of target tokens with the Transformer decoder. This objective teaches the model to predict any random portion of a multimodal sample from any arbitrary conditioning tokens, which has been shown to enable full modality generation at inference time. We optimize \modelname by minimizing the cross-entropy loss over the target tokens in each sample. This loss is applied irrespective of the underlying modality, eliminating the need for modality-specific loss balancing.

Each sample consists of at most 17,160 tokens, as we randomly sample between 1 and 5 views for each multi-view 2D modality from the 20 views available in our dataset. We sample 512 tokens as encoder inputs and 512 tokens as targets for each sample, so the model sees only 3\% of the full sample. The tokens chosen as inputs and targets are determined by the $\alpha$-mix settings described in \cref{supp:data_sampling}. We apply uniform random masking to 2D and 3D modalities and span masking to text.

\noindent \textbf{Multi-Dataset Use:} \glspl{3dgs} are expensive to pseudolabel, as each sample requires 100 renders with specific rendering settings. We therefore train on two datasets: one that includes raw RGB, which is slow to train on, and one that includes \glspl{3dgs}. The dataset including \glspl{3dgs} contains 500k objects,
while the raw-RGB-inclusive dataset contains all 972k objects. During training, we sample from each dataset with probability 0.5.

\noindent \textbf{Optimizer:} We use an AdamW~\cite{loshchilov2017decoupled} optimizer with a \gls{wsd} learning rate scheduler \cite{hu2024minicpm} and square-root decay~\cite{dremov2025training} to enable resumable pretraining. We observe similar performance for models trained with \gls{wsd} scheduling and with cosine scheduling.
Recent work has found that weight decay should be scaled relative to model and dataset size~\cite{wang2024set}. Accordingly, we schedule weight decay according to power laws~\cite{bergsma2025power} relative to the number of tokens seen at any point during training.

\noindent \textbf{Hyperparameter Optimization:} Because we implement $\mu$P transfer in \modelname, we can readily transfer hyperparameters from a small-scale proxy to the full model. We therefore sweep over the optimizer, parameter initialization, and $\mu$P alpha and power-law parameters using a transformer with $dim=128$, which is $8\times$ narrower than \modelname. We run 50 trials of 20 billion tokens each using the Tree-structured Parzen Estimator \cite{watanabe_tpe_tutorial2023} in Optuna \cite{optuna_2019}. The optimal hyperparameters are listed in \cref{tab:model}.

\noindent \textbf{Training schedule:} We train \modelname with the optimized hyperparameters for a total of 900B tokens, including 1B tokens of linear warm-up and 100B tokens of square-root cooldown. 

\begin{table}[ht!]
\centering
\caption{Pre-training configuration used for \modelname}
\label{tab:model}
    \begin{tabular}{l|c}
    \toprule
     Hyperparameter & \modelname  \\ 
     \midrule
     \# Encoder Blocks & 36 \\
     \# Decoder Blocks & 36 \\
     $dim$ & 1024 \\
     \# Attn heads & 16 \\
     Feedforward activation & SwiGLU \cite{shazeer2020swiglu} \\
     Use bias? & False \\
     Post LayerNorm \gls{lns} & True \\
     Post attn/MLP \gls{lns} & True \\
     QK-norm & True \\
     \midrule
     Input token budget & 512 \\
     Target token budget & 512 \\
     Max tokens per sample & 17,160 \\
     Data sampling & Random \& per task (\cref{supp:data_source}) \\
     \midrule
     Image size & 224$^2$ \\
     \# 2D views & $n \in \{1,2,3,4,5\}$ \\
     Repeated sampling & 10 \\
     Data type & bfloat16 \\
     \midrule 
     Optimizer & AdamW \cite{loshchilov2017decoupled} \\
     Opt. Momentum & $\beta_1 = 0.88$, $\beta_2 = 0.948$ \\
     Opt. Epsilon & $\epsilon = 4.2 \times 10^{-8}$ \\
     Learning Rate (LR) Schedule & \gls{wsd} \cite{hu2024minicpm} \\
     LR cooldown shape & Square root decay \cite{dremov2025training} \\
     Max LR & 0.002 \\
     Weight Decay (WD) schedule & Power lines (\cref{supp:training}) \\
     Max WD & 0.37 \\
     WD $c_{\tau}$ & 1.126 \\
     WD $m_{\tau}$ & -0.509 \\
     \midrule
     $\mu$P weight init $\sigma$ & 0.0135 \\
     $\mu$P $\alpha_{in}$ & 1.485 \\
     $\mu$P $\alpha_{out}$ & 1.776 \\
     \midrule
     Training length (\# tokens) & 900B \\
     Warmup length (\# tokens) & 1B \\
     Cooldown length (\# tokens) & 100B \\
     Batch size & 4080 \\
     
     \bottomrule
    \end{tabular}
\end{table}

\section{Transfer Experiments}
\label{supp:transfer}

To demonstrate the versatility of \modelname as a foundational backbone, we evaluate its representation learning capabilities across diverse downstream tasks by appending task-specific heads to the encoder. Although task-specific modality chaining often yields superior results, as evidenced by our \gls{nvs} improvements in \cref{sec:nvs_3dgen}, we intentionally employ a standardized fine-tuning recipe. This approach isolates the inherent quality of the pretrained features and demonstrates the model's efficacy as general-purpose backbone that requires only lightweight adaptation. Specifically, we freeze the core encoder weights and inject \gls{lora} \cite{hu2022lora} modules into the attention layers, setting both the rank and $\alpha$ to 32. We optimize the task-specific heads and the encoder's \gls{lora} parameters using AdamW \cite{loshchilov2017decoupled} with a base learning rate of $10^{-4}$ and a weight decay of 0.05, consistent with our pretraining configuration. Finally, to preserve the robust multimodal priors captured in the earlier layers while enabling stronger adaptation in the deeper network stages and the randomly initialized heads, we apply a layer-wise learning rate decay \cite{clark2020electra} of 0.85, mirroring the transfer learning protocol established by 4M-21 \cite{4m21}.

\subsection{Object Classification}
\label{supp:classification}

\begin{wraptable}{r}{0.44\linewidth}
    \vspace{-0.8em}
    \centering
    \caption{\textbf{3D object classification transfer. }Results on ModelNet40 \cite{wu20153dshapenetsdeeprepresentation} show \modelname can achieve competitive results and successfully incorporate information from diverse 2D and 3D input modalities.}
    \label{tab:transfer/object_classification}
    \resizebox{\linewidth}{!}{
        \begin{tabular}{lc}
        \toprule
        Method & Accuracy $\uparrow$ \\
        \midrule
        DGCNN \cite{wang19dgcnn} & 0.926 \\
        PointNet++ \cite{qi17pointnet++} & 0.930 \\
        SimpleView \cite{goyal21simple_view} & \best{0.939} \\
        GDANet \cite{xu21gdanet} & 0.934 \\
        CurveNet \cite{xiang21curvenet} & \second{0.938} \\
        RPC \cite{ren22rpc} & 0.930 \\
        \midrule
        {\color{gray}ULIP-2 (zero-shot)} \cite{xue2024ulip2} & {\color{gray}0.847} \\
        \midrule
        \modelname (Ours) \textit{2D/3D semantic} & 0.932 \\
        \modelname (Ours) \textit{3D-only} & 0.927 \\
        \bottomrule
        \end{tabular}
    }
    \vspace{-0.8em}
\end{wraptable}

To demonstrate \modelname's ability to fuse different input modalities for a downstream task, we evaluate it on the ModelNet40 \cite{wu20153dshapenetsdeeprepresentation} classification benchmark. Inspired by the zero-shot results of ULIP-2 \cite{xue2024ulip2}, we test the effect of augmenting ULIP-2 features with additional input modalities. The intuition is that redundancy across modalities reduces modality-specific noise, while their complementary information improves overall perception.

Because the sequence length of the encoder output varies with the number of input modalities, we aggregate these features using a cross-attention layer. Specifically, we define the attention queries as learned embeddings representing each target class (\ie, the 40 classes of ModelNet40 \cite{wu20153dshapenetsdeeprepresentation}), while the encoder outputs serve as the keys and values. Before this aggregation, we project the encoder outputs through an MLP and add the modality-specific positional embeddings element-wise, mirroring the architecture of the \modelname decoder. Finally, we apply layer normalization \cite{ba2016layer} to the aggregated class features and linearly project each feature to a single logit per class.

We train the classification head and adapt the backbone end-to-end using a standard cross-entropy loss for 50 epochs. To obtain the tokenized input modalities, we employ the same modality generation pipeline used for the pretraining data (see \cref{supp:pseudolabeling_modalities}). For all experiments, we use ULIP-2 embeddings as a foundational input. In the \textit{3D-only} configuration, we additionally incorporate \glspl{udf} and voxel grids. In the \textit{2D/3D semantic} configuration, we instead include dense DINOv2 \cite{oquab2023dinov2} and CLIP \cite{radford2021clip} feature maps extracted from five random views sampled independently for each object and modality. Refer to \cref{tab:transfer/object_classification} for the quantitative results. When using multi-view 2D inputs, we provide the available camera extrinsics and intrinsics. Given that the pretraining phase was restricted to normalized objects and fixed camera-to-origin distance, we transform the poses so that they match the distribution of camera positions seen during pretraining.

\subsection{3D Pose Prediction}
\label{supp:3d_pose_prediction}

\begin{table}[t!]
    \centering
    \caption{\textbf{Pose prediction metrics.} We follow the evaluation by Wang \etal \cite{wang2019normalizedobjectcoordinatespace} and report thresholded intersection over union on the 3D bounding boxes as well as mean average precision values at different thresholds of translation and angular errors.}
    \label{tab:pose_prediction_metrics}
    \resizebox{\linewidth}{!}{
    \begin{tabular}{lccccccccc}
    \toprule
    Method& 3D IoU@25$\uparrow$ & 3D IoU@50$\uparrow$ & 3D IoU@75$\uparrow$ & 5$\degree$2cm$\uparrow$ & 5$\degree$5cm$\uparrow$ & 10$\degree$2cm$\uparrow$ & 10$\degree$5cm$\uparrow$ & 10$\degree$10cm$\uparrow$ \\
    \midrule
    NOCS \cite{wang2019normalizedobjectcoordinatespace} &  84.9 & 80.5 & - & - & 9.5 & - & 26.7 & 26.7 \\
    \midrule
    \modelname w/ GT bboxes & 99.6 & 95.7 & 53.2 & 17.7& 17.8 & 34.5& 35.5 & 35.5 \\
    \modelname w/ Mask R-CNN \cite{Tian_2020_deformnet} bboxes & 94.0 & 73.9 & 10.2 & 16.6 & 16.6 & 32.8 & 33.7 & 34.0 \\
    \bottomrule
    \end{tabular}
    }
\end{table}

While object classification is closely aligned with our pretraining data, \modelname also adapts seamlessly to tasks involving single-view inputs and real-world images. To showcase this capability, we evaluate our model on 3D pose prediction, which we frame as a \gls{nocs} prediction problem \cite{wang2019normalizedobjectcoordinatespace}. Concretely, we replace the DINOv2 \cite{oquab2023dinov2} backbone used in OmniNOCS \cite{krishnan2024omninocsunifiednocsdataset} with \modelname and retain the same DPT head \cite{irshad2024nerfmae} to fuse intermediate layer features and predict both a \gls{nocs} map and a validity mask. We further predict object sizes, 3D centroids, and the rotations of the enclosing 3D bounding boxes with convolutional heads. The input to \modelname consists of a single image provided through the raw RGB modality; following the OmniNOCS protocol \cite{krishnan2024omninocsunifiednocsdataset}, we obtain it by applying RoIAlign \cite{he2017mask} to the original image using the provided 2D bounding boxes. We train the full model end to end with the same loss as OmniNOCS \cite{krishnan2024omninocsunifiednocsdataset}, using our default transfer hyperparameters.

Unlike the other transfer tasks (\ie, object classification and grasping), where Plücker coordinates encode the geometric relationships between views, the monocular setting requires encoding only per-pixel ray geometry within a single frame. In this case, we fix a canonical front-facing camera position and only vary the field of view. Note that, while the extrinsic component of the Plücker embedding collapses to encoding intrinsics only, the ray direction still varies per pixel within an image as the field of view changes. This is precisely the information we seek to encode in the monocular setting, where there are no known extrinsics and no need to establish geometric relationships between multiple input views.

In \cref{fig:nocs_qual}, we compare \modelname against the original \gls{nocs} baseline \cite{wang2019normalizedobjectcoordinatespace} and Omni\gls{nocs} \cite{krishnan2024omninocsunifiednocsdataset} on the \gls{nocs}-Real275 evaluation set. The original \gls{nocs} baseline \cite{wang2019normalizedobjectcoordinatespace} is trained directly on the \gls{nocs}-Real275 training split. In contrast, Omni\gls{nocs} \cite{krishnan2024omninocsunifiednocsdataset} is trained on a large aggregated mixture containing around half a million instances, including proprietary subsets such as the \gls{nocs} annotations for the Waymo dataset \cite{waymo_open_dataset}. For evaluation on \gls{nocs}-Real275, the Omni\gls{nocs} authors explicitly excluded this dataset from their training mixture, making their result a measure of zero-shot cross-dataset transfer.

Our fine-tuning setup for \modelname operates under different constraints. We use a substantially smaller, strictly open-source subset of the Omni\gls{nocs} data aggregation \cite{krishnan2024omninocsunifiednocsdataset}. Specifically, our training mixture comprises \gls{nocs}-Real275 \cite{wang2019normalizedobjectcoordinatespace}, Objectron \cite{objectron2021}, KITTI \cite{kitti}, and ARKitScenes \cite{dehghan2021arkitscenes}, \ie, 4 of the 11 datasets included in the Omni\gls{nocs} mixture. Together, these datasets account for roughly 27\% of the total images and 19\% of the total instances. Because our overall data volume is much smaller than that used by Omni\gls{nocs}, and because neither the Omni\gls{nocs} code nor model is public, we include the \gls{nocs}-Real275 training split in our fine-tuning mixture to provide sufficient in-domain supervision. Consequently, although \modelname is trained on far less data overall than Omni\gls{nocs}, it shares the advantage of in-domain training data with the original \gls{nocs} baseline. The test split of \gls{nocs}-Real275 remains strictly unseen during training.

\begin{figure}[t]
    \centering
    \begin{subfigure}[b]{.24\linewidth}
        \includegraphics[width=\linewidth]{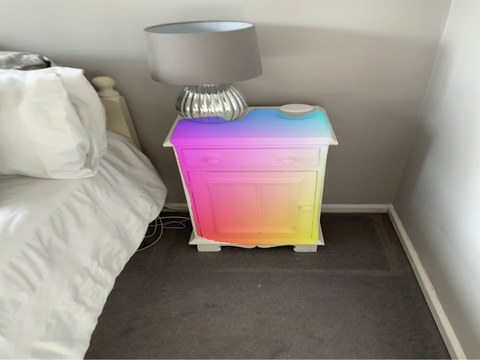}
    \end{subfigure}
    \begin{subfigure}[b]{.24\linewidth}
        \includegraphics[width=\linewidth]{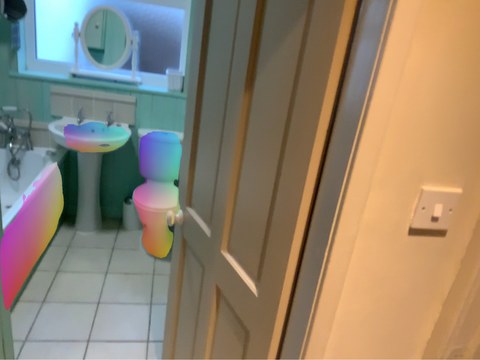}
    \end{subfigure}
    \begin{subfigure}[b]{.24\linewidth}
        \includegraphics[width=\linewidth]{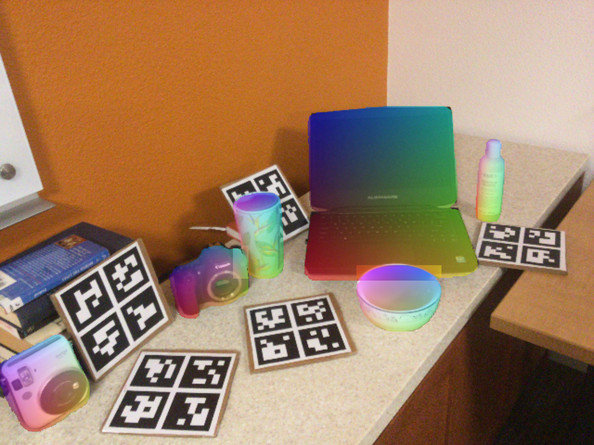}
    \end{subfigure}
    \begin{subfigure}[b]{.24\linewidth}
        \includegraphics[width=\linewidth]{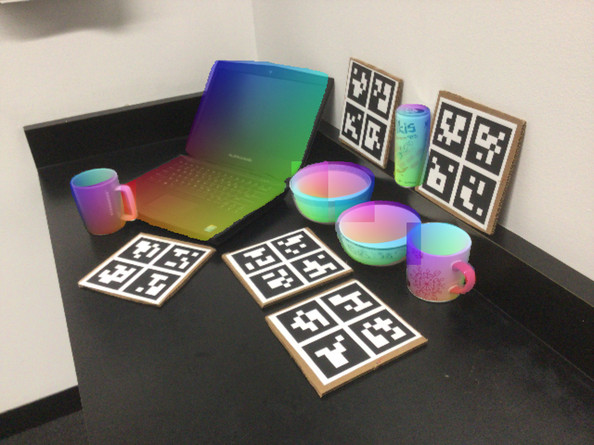}
    \end{subfigure}
    \caption{\textbf{Additional qualitative NOCS transfer examples. }Predicted masks and NOCS overlaid on the original image. The two left images are from ARKITScenes \cite{dehghan2021arkitscenes} while the two right images are from NOCS-Real275 \cite{wang2019normalizedobjectcoordinatespace}.}
    \label{fig:extra_nocs_qual}
\end{figure}

In \cref{fig:nocs_qual} we can see how \modelname is able to predict accurate \gls{nocs} and instance masks. The left image is from \gls{nocs}-Real275 \cite{wang2019normalizedobjectcoordinatespace} and the right one from Objectron \cite{objectron2021}. We provide some additional visualizations in \cref{fig:extra_nocs_qual}.

Besides the \gls{nocs} and mask prediction results provided in \cref{fig:nocs_qual}, we also add pose prediction metrics in \cref{tab:pose_prediction_metrics}. For direct comparison to Wang \etal \cite{wang2019normalizedobjectcoordinatespace}, we perform Umeyama alignment \cite{umeyama1991least} with RANSAC \cite{fischler1981ransac} using sensed depth together with the predicted \gls{nocs} map and mask. We compute the reported metrics with the original code by Wang \etal \cite{wang2019normalizedobjectcoordinatespace}, including their computation of 3D IoU (using axis-aligned boxes in camera coordinates, with size computed as $2 \times \max(|\text{predicted NOCS extent}|) \times s_{\text{fitted\_scale}}$, where $\text{fitted\_scale}$ is obtained from the depth-based Umeyama fit) and their mAP evaluation. Following OmniNOCS’s \cite{krishnan2024omninocsunifiednocsdataset} own formulation, our model assumes instances are supplied as 2D box prompts. To make the comparison fairer with Wang \etal \cite{wang2019normalizedobjectcoordinatespace}, we also evaluate our model when the bounding boxes are predicted using an external Mask R-CNN \cite{he2017mask}, namely DeformNet \cite{Tian_2020_deformnet}.

\subsection{Grasp Prediction}

\begin{table}[t!]
    \caption{\textbf{Grasp prediction transfer.} Metrics on the MultiDex \cite{gendexgrasp-multidex} dataset, including grasp success rates (Suc.6 and Suc.1), maximum penetration, and the diversity of the predicted grasps. A grasp is considered successful if the object's displacement under perturbation is at most 2 cm in at least one direction (Suc.1) or in all six axis-aligned directions (Suc.6). We compute these metrics by simulating the predicted grasps in IsaacGym \cite{makoviychuk2021isaac}. We additionally compare against a DINOv2 baseline to isolate the effect of the pretrained backbone.}
    \label{tab:grasp_prediction}
    \centering
    \begin{tabular}{lcccc}
        \toprule
        Method &{Suc.6 $\uparrow$} & {Suc.1 $\uparrow$} & {Pen. $\downarrow$} & {Div $\uparrow$}\\ \midrule
        UniDexGrasp~\cite{xu2023unidexgrasp}  & 23.7 & 65.5 & 24.5 & 0.14 \\
        GraspTTA~\cite{grasptta}  & 21.0 & 65.3 & 21.2 & 0.10  \\
        SceneDiffuser~\cite{scenediffuser}  & 28.3 & 74.8 & 25.1 & 0.15 \\
        UGG~\cite{lu2023ugg}  & 46.0 & 83.2 & 24.5 & 0.14 \\
        DGA \cite{zhong2025dexgrasp} & \second{54.8} & {90.8} & {18.9} & {0.25} \\
        DGA w/ LLM \cite{zhong2025dexgrasp} & {53.1} & \second{91.2} & {18.8} & {0.23} \\
        \midrule
        DINOv2 \cite{oquab2023dinov2} w/ standard diffusion	&4.4	&58.4	& 18.5	&\textbf{0.39} \\
        DINOv2 \cite{oquab2023dinov2} w/ physics-based guidance \cite{zhong2025dexgrasp} &	21.6	& 84.0 &	\second{14.3}	& \second{0.34} \\
        \midrule
        \modelname (ours) w/ standard diffusion sampling & 3.6 & 83.9 & \textbf{13.2} & 0.11 \\
        \modelname (ours) w/ physics-guided sampling \cite{zhong2025dexgrasp} & \textbf{83.3} & \textbf{96.7} & {15.9} & 0.16 \\
        \bottomrule
    \end{tabular}
\end{table}

Finally, we evaluate \modelname on the challenging task of dexterous grasping. The goal is to predict the full set of articulation parameters across all degrees of freedom of a robotic hand (specifically, a ShadowHand) so that it can execute a stable, physically plausible grasp. Given the complexity of hand-object interactions, this problem demands highly accurate 3D geometric perception. Whereas most existing approaches rely on sparse point clouds as input \cite{zhong2025dexgrasp,xu2023unidexgrasp,grasptta,scenediffuser,lu2023ugg}, multi-view images provide a richer and denser signal, offering stronger cues for detailed surface geometry estimation. Although \modelname natively supports a broad range of input modalities for downstream tasks, as demonstrated in \cref{supp:classification}, we restrict the input in this experiment to raw multi-view RGB. This design choice highlights the model's practical utility by showing that it can extract robust 3D spatial understanding directly from readily available real-world camera inputs.

We follow the architecture of DexGrasp Anything \cite{zhong2025dexgrasp}, replacing its Point Transformer \cite{zhao2021point} backbone with \modelname while retaining the original training objective. We use the text-unconditioned variant of DexGrasp Anything to ensure that grasp generation is driven solely by the visual features extracted by \modelname. These features then condition a U-Net \cite{ronneberger2015u}, which iteratively denoises the hand articulation parameters.

We present a quantitative comparison between \modelname and task-specific baselines on the MultiDex dataset \cite{gendexgrasp-multidex} in \cref{tab:grasp_prediction}. We first evaluate our method using standard DDPM sampling \cite{ddpm} at inference time. Under this regime, the model achieves a near-zero success rate when subjected to external forces along all axis-aligned directions. However, it maintains a high success rate under single-direction perturbations. Together with the low penetration values, this suggests that vanilla sampling tends to produce brittle, superficial contacts rather than robust, force-resistant grasps. In contrast, when combined with the physics-guided sampler introduced by DexGrasp Anything \cite{zhong2025dexgrasp}, \modelname outperforms all task-specific baselines on the success metrics. The only metric on which our method trails is grasp diversity, suggesting that the predicted distributions capture highly accurate but more sharply concentrated modes of valid grasps than prior methods.

To isolate the contribution of the pretrained representations learned by \modelname, we compare against a frozen DINOv2 \cite{oquab2023dinov2} backbone with \gls{lora} \cite{hu2022lora} adaptation trained under identical conditions. In this case, each view is encoded independently by the vision backbone and aggregated by the decoder. As shown in \cref{tab:grasp_prediction}, \modelname substantially outperforms DINOv2 across all metrics except diversity, confirming that the improvement stems from joint multimodal pretraining and native fusion of multi-view inputs rather than the multi-view input modality alone.

\begin{figure}[t!]
    \centering
    \iflatexml
    \includegraphics[width=\linewidth]{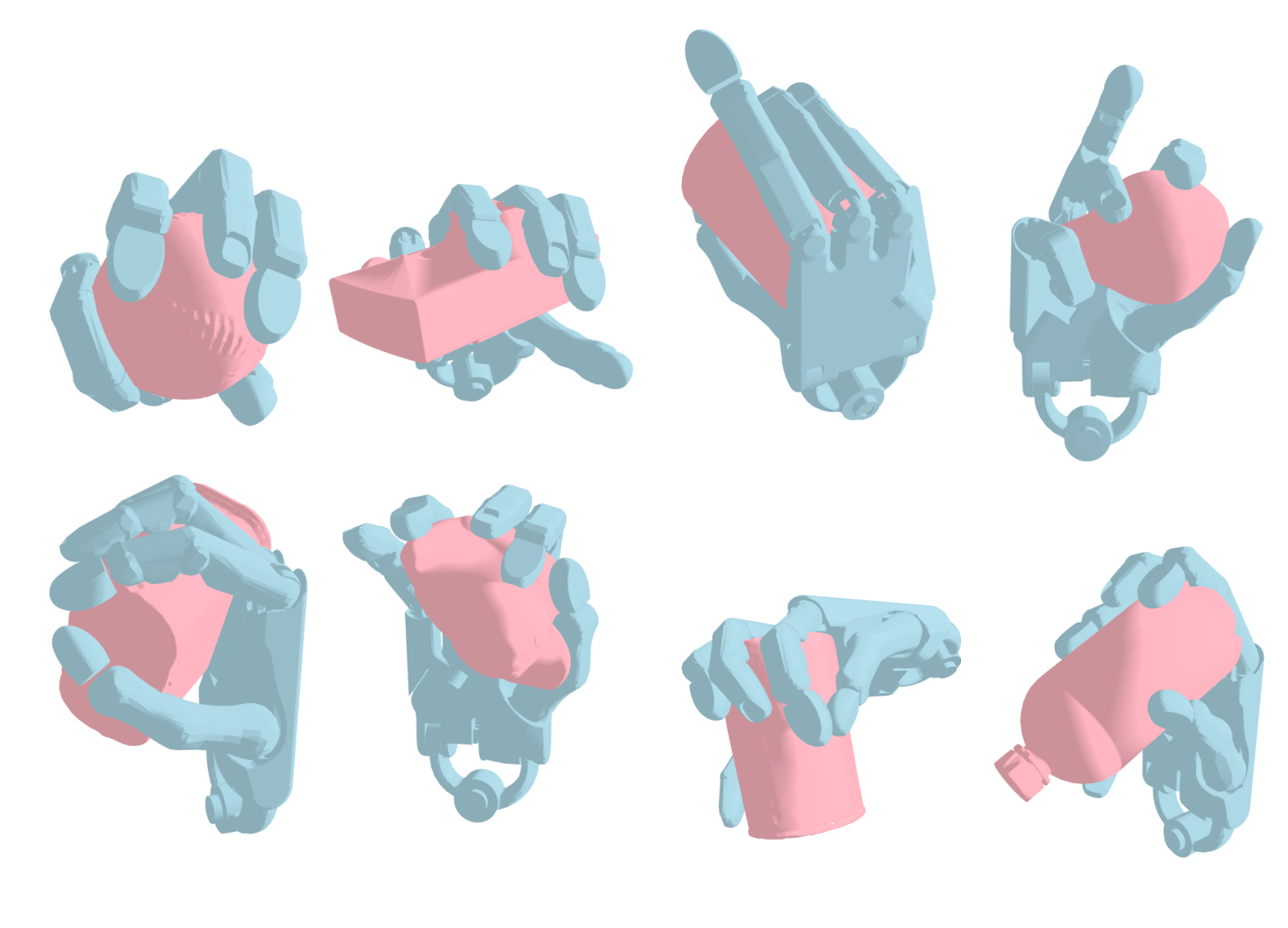}
    \else
    \begin{subfigure}[t]{.24\linewidth}
        \includegraphics[width=\linewidth]{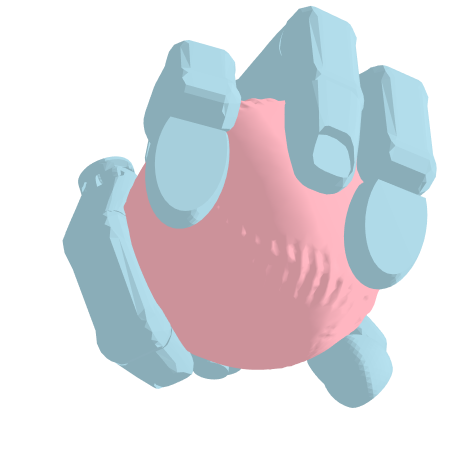}
    \end{subfigure}
    \begin{subfigure}[t]{.24\linewidth}
        \includegraphics[width=\linewidth]{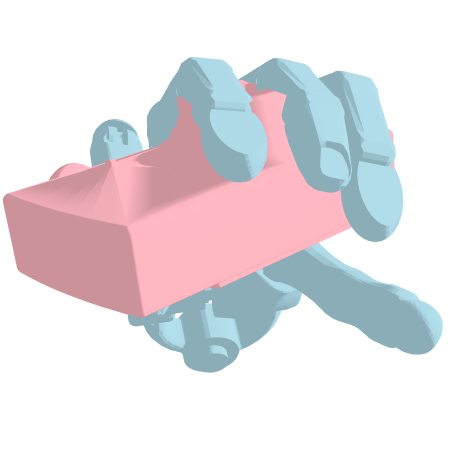}
    \end{subfigure}
    \begin{subfigure}[t]{.24\linewidth}
        \includegraphics[width=\linewidth]{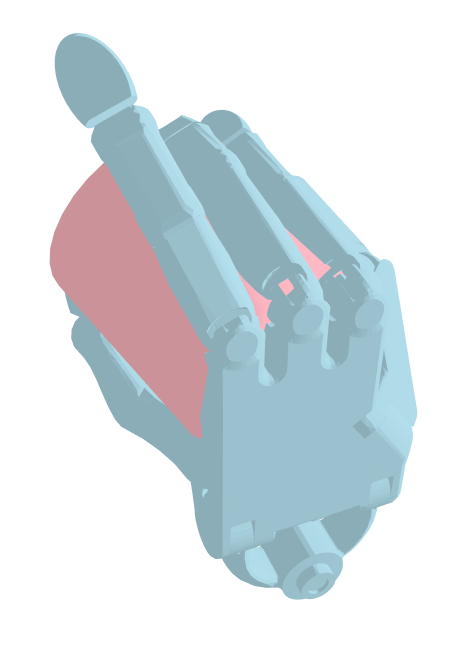}
    \end{subfigure}
    \begin{subfigure}[t]{.24\linewidth}
        \includegraphics[width=\linewidth]{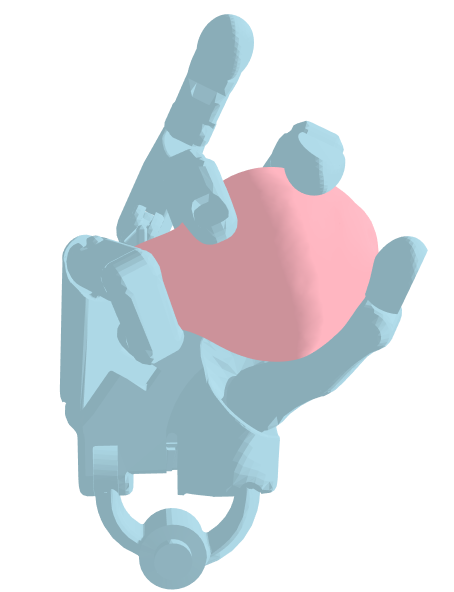}
    \end{subfigure}

    \begin{subfigure}[t]{.24\linewidth}
        \includegraphics[width=\linewidth]{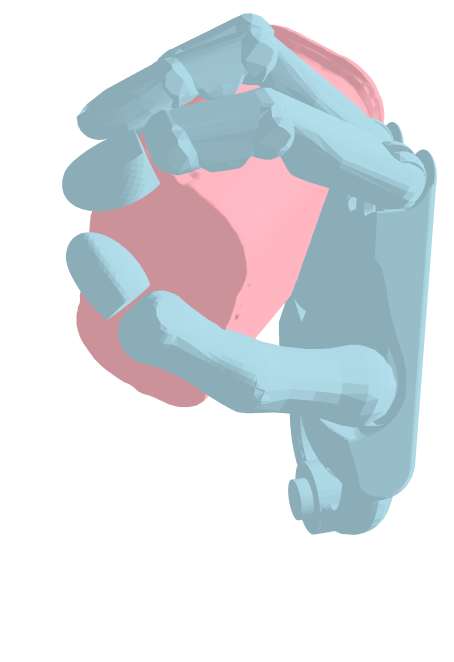}
    \end{subfigure}
    \begin{subfigure}[t]{.24\linewidth}
        \includegraphics[width=\linewidth]{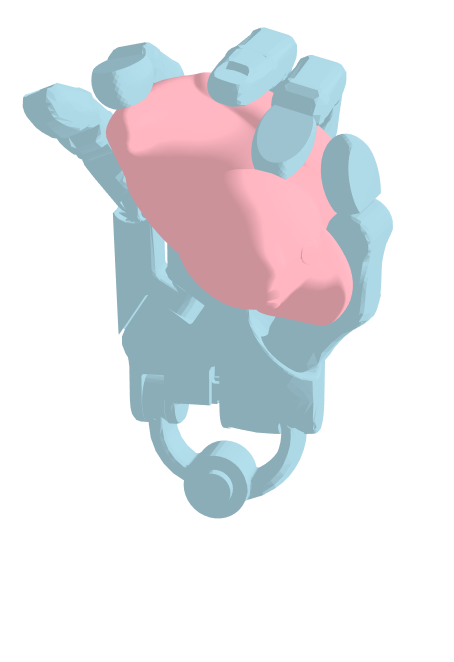}
    \end{subfigure}
    \begin{subfigure}[t]{.24\linewidth}
        \includegraphics[width=\linewidth]{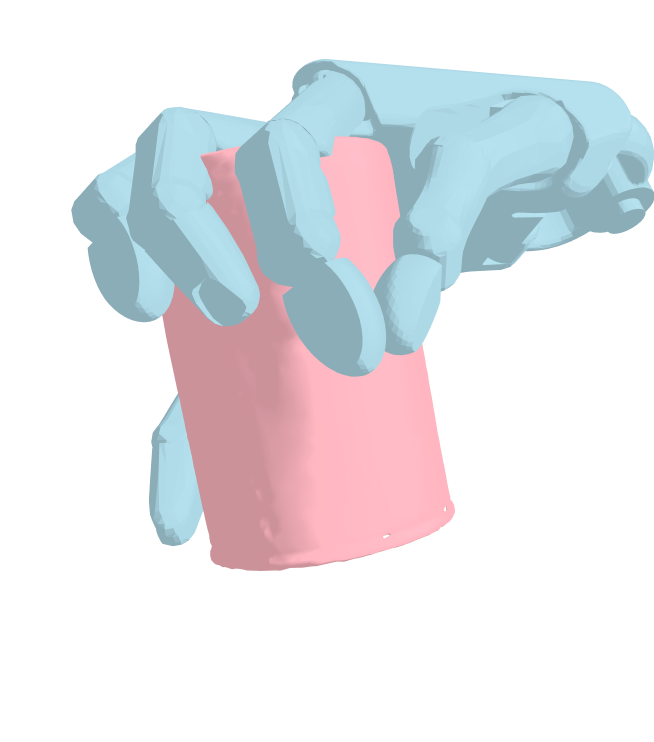}
    \end{subfigure}
    \begin{subfigure}[t]{.24\linewidth}
        \includegraphics[width=\linewidth]{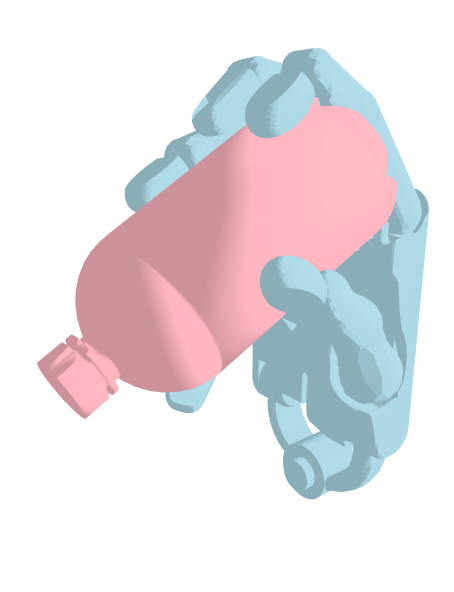}
    \end{subfigure}
    \fi
    \caption{\textbf{Additional sample grasps. }Predictions by \modelname on objects from MultiDex \cite{gendexgrasp-multidex}.}
    \label{fig:extra_grasp_examples}
\end{figure}

When interpreting these results, it is important to account for the differences in input modality across the evaluated methods. Whereas the baseline models take sparse point clouds as their sole input, \modelname is conditioned primarily on dense multi-view RGB observations. In addition, the physics-guided sampler iteratively refines the predicted hand parameter distribution using collision and contact heuristics derived from an input point cloud. As a result, our full pipeline operates in a richer multimodal setting, combining the dense geometric cues of multi-view images for global feature extraction with the explicit spatial constraints provided by point clouds during sampling. We provide additional qualitative grasp predictions in \cref{fig:extra_grasp_examples}.

\section{Computational Resources}
\label{sec:compute}

Training the final 1B version of \modelname was done on 64 4xH200 120GB nodes for 7 days. Models used in ablations that are trained for 500B tokens can be trained in 3.5 days on the same compute.

The tokenizers each took varying amounts of time to train. The \gls{udf}, Voxel, \gls{nerf} grid and ULIP-2 tokenizers each took 24 hours to train on 8 A100 GPUs, while the partfield and \gls{nerf} weight tokenizers required training on 6 4xH200 GPU nodes for 2 days. The \gls{3dgs} tokenizer took 12 hours to train on 32 4xH200 GPU nodes.

This research project used beyond the compute stated here through an extensive development period of both the 3D tokenizers and the \modelname model.

\section{Broader Impact}
\label{sec:impact}

\modelname is an any-to-any foundation model capable of natively operating across dimensions. We have intentionally developed a general framework that can be re-employed by other practitioners who wish to learn from cross-dimensional data. Previous large-scale multimodal models have been adapted for scientific discovery~\cite{nedungadi2024mmearth,wu2025eyecare,PENG2026103951}, and it is our hope that our generalization of the data forms that can be accepted by any-to-any multimodal models will further this effort. We are committed to open-sourcing our models, code, and data to enable broad interaction with our model and framework.

As our model is capable of any-to-any prediction, it is inherently a generative model, and as such, has the capacity to be used to develop content that may have negative societal impacts. While our model is currently not likely to be capable of such harm due to the limitations brought on by its smaller relative data and model scale, our proposed framework allows for generation from arbitrary input forms, which may pose risks when scaled. Our model was trained on an open source dataset, Objaverse-XL~\cite{Deitke2023ObjaverseXLAU}, and as such, the data that it has observed is public. We hope that this, along with our commitment to open-sourcing our work, will provide transparency as to our model's capabilities and enable quick action if issues arise with the data used that are currently unknown to the community.